\pdfoutput=1
\documentclass[10pt,a4paper]{article}
\usepackage[T1]{fontenc}
\usepackage[utf8]{inputenc}
\usepackage{amsmath}
\usepackage{XCharter}
\usepackage[charter,vvarbb,scaled=1.04]{newtxmath}
\usepackage[scaled=0.88]{helvet}
\usepackage[a4paper,top=18mm,bottom=17mm,left=19mm,right=19mm,headheight=13pt,footskip=8mm]{geometry}
\usepackage{microtype}
\usepackage{graphicx}
\usepackage{booktabs,colortbl,adjustbox,array}
\usepackage[table]{xcolor}
\usepackage[font=small,labelfont={bf,sf,color=brand},labelsep=quad,skip=6pt,figurename=Fig.]{caption}
\usepackage{titlesec}
\usepackage{fancyhdr}
\usepackage{enumitem}
\usepackage[most]{tcolorbox}
\usepackage[section]{placeins}
\usepackage{float}
\usepackage[colorlinks=true,linkcolor=brand,citecolor=brand,urlcolor=brand,pdfusetitle]{hyperref}

\definecolor{brand}{HTML}{305F91}
\definecolor{ink}{HTML}{14263A}
\definecolor{notegray}{HTML}{4A5868}
\definecolor{rule}{HTML}{C8D3E0}
\definecolor{rowours}{HTML}{E3EDF8}
\definecolor{rowsub}{HTML}{F0F5FB}
\definecolor{boxfill}{HTML}{F4F7FB}

\color{ink}
\setlist{leftmargin=1.6em,itemsep=0.25em,topsep=0.3em}

\titleformat{\section}{\Large\bfseries\sffamily\color{brand}}{\thesection}{0.8em}{}[{\vspace{2pt}\color{rule}\titlerule[0.6pt]}]
\titleformat{\subsection}{\large\bfseries\sffamily\color{ink}}{\thesubsection}{0.7em}{}
\titleformat{\paragraph}[runin]{\bfseries\sffamily}{}{0pt}{}[.]
\titlespacing*{\section}{0pt}{1.6em}{0.7em}
\titlespacing*{\subsection}{0pt}{1.1em}{0.35em}

\newtcolorbox{casebox}[1]{enhanced,breakable,colback=boxfill,colframe=brand,boxrule=0pt,leftrule=2.4pt,arc=0pt,
  left=10pt,right=10pt,top=8pt,bottom=8pt,before skip=1em,after skip=1em,before upper={\setlength{\parskip}{0.5em}},
  title={#1},coltitle=brand,fonttitle=\small\bfseries\sffamily,attach title to upper={\par\smallskip},colbacktitle=boxfill}
\newtcolorbox{abstractbox}{enhanced,colback=boxfill,colframe=brand,boxrule=0pt,toprule=1.2pt,arc=0pt,
  left=10pt,right=10pt,top=5.5pt,bottom=5.5pt,before skip=4pt,after skip=8pt,before upper={\fontsize{8.6}{11.1}\selectfont\setlength{\parskip}{0.28em}}}

\title{MimicDuo: \textbf{Co-Designed Differentiable Physics and Policy Learning for General Humanoid Motion Tracking in Minutes}}
\author{Yufei Jia, Zhanxiang Cao, Simiao Wang, Zifan Wang, Meng Li, Heng Zhang, Hanqing Cui, Yue Gao, Mingrui Yu}
\date{}

\begin{document}
\thispagestyle{plain}
\begingroup
\noindent\includegraphics[height=16pt]{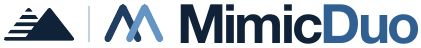}\hfill{\footnotesize\sffamily\color{notegray}2026.12}\par
\vspace{4pt}{\color{brand}\hrule height 1.1pt}\vspace{6pt}
{\centering\fontsize{14.5}{18.5}\selectfont\bfseries\sffamily\color{ink} {\color{brand}MimicDuo:} Co-Designed Differentiable Physics and Policy Learning\\for General Humanoid Motion Tracking in Minutes\par}
\vspace{5.5pt}
{\centering\fontsize{9.2}{12}\selectfont\sffamily \mbox{Yufei Jia\textsuperscript{1*}} \hspace{0.85em} \mbox{Zhanxiang Cao\textsuperscript{2,3*}} \hspace{0.85em} \mbox{Simiao Wang\textsuperscript{4}} \hspace{0.85em} \mbox{Zifan Wang\textsuperscript{5}} \hspace{0.85em} \mbox{Meng Li\textsuperscript{6}} \\[1.2pt] \mbox{Heng Zhang\textsuperscript{7\textdagger{}}} \hspace{0.85em} \mbox{Hanqing Cui\textsuperscript{7\textdagger{}}} \hspace{0.85em} \mbox{Yue Gao\textsuperscript{2,3\textdagger{}}} \hspace{0.85em} \mbox{Mingrui Yu\textsuperscript{8\textdagger{}}}\par}
\vspace{2.5pt}
{\centering\fontsize{7.4}{9.6}\selectfont\sffamily\color{notegray} \mbox{\textsuperscript{1}Tsinghua University (THU)} \hspace{0.8em} \mbox{\textsuperscript{2}Shanghai Jiao Tong University (SJTU)} \hspace{0.8em} \mbox{\textsuperscript{3}Shanghai Innovation Institute (SII)} \\[0.8pt] \mbox{\textsuperscript{4}AIR, Tsinghua University} \hspace{0.8em} \mbox{\textsuperscript{5}HKUST(GZ)} \hspace{0.8em} \mbox{\textsuperscript{6}Northeastern University (NEU)} \hspace{0.8em} \mbox{\textsuperscript{7}Motphys} \hspace{0.8em} \mbox{\textsuperscript{8}UC Berkeley}\par}
\vspace{2pt}
{\centering\fontsize{7}{9.2}\selectfont\sffamily\color{notegray} \textsuperscript{*} Equal contribution \hspace{1em} \textsuperscript{\textdagger{}} Advising \hspace{1em} Correspondence: Yufei Jia \textless{}\href{mailto:jyf23@mails.tsinghua.edu.cn}{\nolinkurl{jyf23@mails.tsinghua.edu.cn}}\textgreater{}\par}
\vspace{3pt}
{\centering\fontsize{8.3}{10.8}\selectfont\sffamily\color{ink} \textbf{Project Page:} \href{https://mimicduo.github.io}{https://mimicduo.github.io}\par}
\vspace{4pt}{\color{rule}\hrule height 0.6pt}
\endgroup

{\setlength{\intextsep}{3pt}
\begin{figure}[H]
\centering
\captionsetup{font=footnotesize,skip=4pt}
\includegraphics[width=0.83\linewidth]{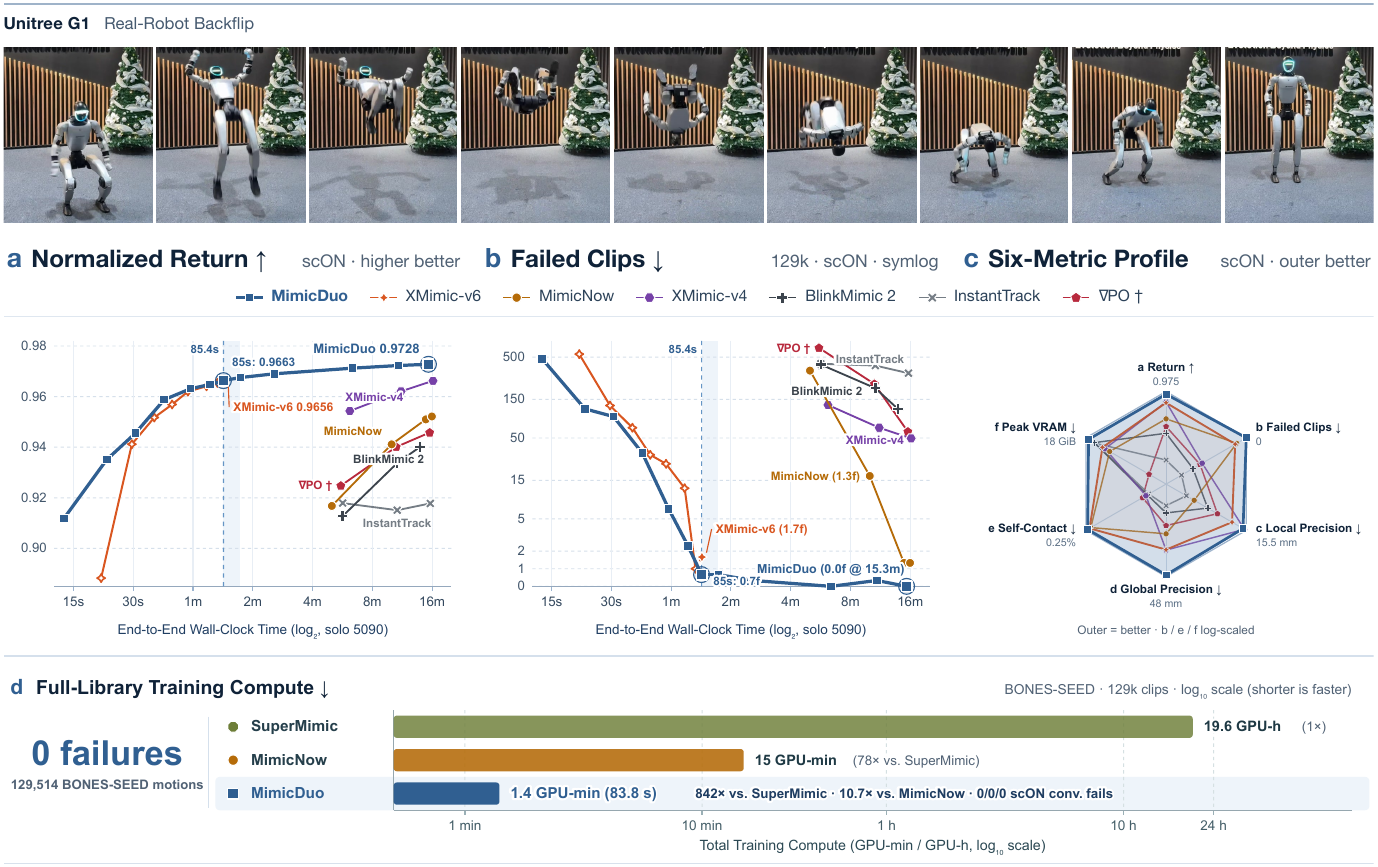}
\renewcommand{\thefigure}{1}\renewcommand{\theHfigure}{F1}
\caption{\textbf{Minute-level convergence, overall profile, and training compute on a single RTX 5090.} Top: Unitree G1 backflip on the real robot. (a--b) Tracking quality versus training wall-clock time (log scale, from process start to weight delivery) on all 129,514 BONES-SEED motions in MuJoCo-Warp with self-collision forces enabled (scON). MimicDuo uses no world model; at about 85 s it matches the delivery time of XMimic-v6, the fastest world-model baseline, and at 15.3 min all three seeds have zero failures. (c) Radar chart of six metrics (a return, b failed motions, c local accuracy, d global accuracy, e self-contact, f peak memory); outer is better, and axes b, e, f are logarithmic. (d) Training compute needed to reach zero failures on all 129,514 motions (log scale): SuperMimic and MimicNow as reported in the MimicNow paper, MimicDuo at the checkpoint where all three seeds have zero standard-criterion failures under scON. \textdagger{} RTX 6000D; all others on a single RTX 5090. Hollow markers: one seed; filled markers: mean of 2--3 seeds.}\label{fig:1}
\end{figure}

}
\begin{abstractbox}
{\small\bfseries\sffamily\color{brand}Abstract}\par\vspace{1.5pt}
Training one whole-body humanoid tracking policy on a hundred thousand motions involves two time scales: pose error is local and correctable as it appears, while falls often stem from yaw or gait-phase drift begun seconds earlier. Short-window differentiable simulation gives accurate gradients but cannot see such drift, so existing methods screen the library with a learned world model.

Finding drift needs only full-clip forward rollouts, and correcting it only short-window gradients: the state the policy reaches, not the gradient, should cross the long horizon. The simulator must sweep the library repeatedly and backpropagate through short windows in little memory, on the same dynamics, so algorithm and engine must be co-designed. We present \textbf{MimicDuo}, which co-designs policy optimization with \textbf{MotrixGrad}, a differentiable solver for a fixed rigid-body topology, and trains on two horizons in one physics simulation without a world model.

On a single RTX 5090, evaluated in independent MuJoCo-Warp with self-collision forces on all \textbf{129,514} BONES-SEED motions, MimicDuo at \textbf{85 seconds} surpasses the fastest world-model baseline at equal time in return, failures, global error, and self-contact. After about \textbf{15 minutes}, all three seeds reach \textbf{zero failures}, with \textbf{30\%} lower global error and the highest zero-shot return on an unseen library.

\vspace{1.5pt}{\fontsize{7.8}{10}\selectfont\sffamily\textbf{Keywords}\quad Differentiable Physics \textperiodcentered{} Whole-Body Motion Tracking \textperiodcentered{} Two-Horizon Training \textperiodcentered{} Engine--Algorithm Co-Design \textperiodcentered{} Humanoid Robots}
\end{abstractbox}

\section{Introduction}\label{sec:intro}

Having one policy track a large library of human motions is a main route to general whole-body control for humanoid robots: as motion data and model size grow, motion tracking is becoming the basis of natural and general whole-body control~\cite{r1}. The price of size is training cost, which first-order policy gradients through differentiable models have lowered substantially~\cite{r2}. This paper is concerned with training efficiency and quality at this size, and uses the 129,514 BONES-SEED~\cite{r3} motions that match the public MimicNow index~\cite{r4}, about 263 hours of continuous playback at 50 Hz.

At this size, tracking accurately and not falling are no longer the same problem. Tracking error is local: a wrist a few centimeters off the reference during a dance does not affect balance, and such error can be observed and corrected the moment it appears. A fall is different, because its cause often precedes its symptom by seconds: yaw and gait-phase drift that accumulate slowly through consecutive turns or jump landings may surface as instability at a later foot exchange. Once more than 99.9\% of the clips are completed stably, random sampling almost never reaches the states that lead to a fall.

Recent minute-level training methods have advanced this problem from two directions. Differentiable-simulation methods, represented by \textbf{$\nabla$Mimic}~\cite{r5} and \textbf{$\nabla$PO}~\cite{r6}, compute analytic gradients through short windows of contact-rich rigid-body simulation; they bring policy training down to minutes and reach high local tracking accuracy. Methods represented by \textbf{MimicNow}~\cite{r4} and \textbf{XMimic}~\cite{r7} compute policy gradients through a learned world model: MimicNow screens the whole library with the world model, verifies candidates in physics simulation, and reports zero failures on a 100,000-clip library; in our single-GPU reruns, XMimic-v6 delivers a full-library policy in about 86 seconds. Each route solves half of the problem. Short-window physics gradients are accurate, but a window does not see drift that began seconds earlier. A world model screens the library cheaply, but screening and differentiation then rely on approximate dynamics that must be fitted separately, and whose states must be converted to and from the physics simulation. Whether one physics simulation can do both is the question this paper addresses.

Our starting point is a simple observation: finding drift and correcting drift are two different jobs, with different time horizons and different computational costs. Finding drift requires executing the whole motion, but only forward. Correcting drift requires gradients, but only over the short stretch in which the drift turns into instability. What needs to cross the long horizon is therefore the state, not the gradient: once the states that the policy actually reaches, already off the reference, are stored, a short-window gradient suffices to correct an instability that started building seconds earlier.

This approach places two demands on the simulator. First, one forward pass over the whole library must be cheap enough to repeat during training. Second, short-window backpropagation must use little enough memory to share one consumer GPU with screening. Both must also run on the same dynamics, so that a stored state can serve directly as the starting point of differentiation. The flexibility that general-purpose physics engines keep in order to support arbitrary mechanisms makes it hard to meet these demands together on one GPU; conversely, an engine that serves just two workloads, full-library forward screening and short-window backpropagation, can be specialized to a fixed robot topology. The algorithm and the engine therefore need to be designed together.

We therefore propose \textbf{MimicDuo}, where "Duo" refers to the co-design of algorithm and engine. On the algorithm side, over the long horizon a deterministic policy executes each full motion from its first frame and records the states it actually reaches before instability, together with the proprioceptive history. Over the short horizon the policy branches from these states and, following maximum-entropy analytic policy gradients~\cite{r8}, backpropagates closed-loop physics gradients of at most 0.48 s directly into the parameters of a stochastic policy, while a distributional value network accounts for the return beyond the window (\hyperref[sec:method]{Section 4}). On the engine side, we build \textbf{MotrixGrad}, a differentiable solver for the fixed rigid-body topology of the Unitree G1, which obtains high forward throughput and low backward memory from sparse contact solves and implicit adjoint differentiation: at 16,384 parallel environments its forward throughput is \textbf{5.2$\times$} that of MuJoCo-Warp, and its forward-plus-backward peak memory is under 30\% of NablaEngine's (\hyperref[sec:engine]{Section 5.2}). Because screening and differentiation use the same dynamics, training needs no world model and no conversion between two state representations.

On a single RTX 5090, we move the policies of all methods into the independent MuJoCo-Warp simulator and evaluate them on all 129,514 motions with self-collision forces enabled (denoted scON). At about \textbf{85 seconds}, the delivery time of XMimic-v6, the fastest world-model baseline to date, a single MimicDuo training run already leads in normalized return, failures, global trajectory error, and self-contact rate. At \textbf{15.3 minutes}, all three seeds have \textbf{zero failures} under the standard criterion in three simulators, global trajectory error is about 30\% below XMimic-v6, and perturbation recovery and zero-shot return on an unseen library are the best among all methods (Fig. 1). The limbs of a real robot cannot pass through each other, so we use evaluation with self-collision forces as the primary measure and also report results without them (scOFF) for comparison with prior work.

Our contributions are as follows:

\begin{enumerate}
\item \textbf{MimicDuo, a two-horizon training framework.} Within one physics simulation, long-horizon forward screening of the whole library finds instabilities, and short-horizon analytic gradients branching from pre-failure states correct them, with no world model.
\item \textbf{A short-horizon optimization method for contact-rich tracking of 100,000 motions.} It combines maximum-entropy analytic policy gradients with distributional value estimation and an observation interface that contains deployable quantities only, so that the policy can be delivered at any time during training.
\item \textbf{MotrixGrad, a differentiable rigid-body solver for a fixed topology.} Discrete impulse balance, sparse Newton--Cholesky solves, and implicit adjoint differentiation let full-library forward screening and short-window backpropagation share one consumer GPU.
\item \textbf{A full-library evaluation with body self-collision as the primary measure.} We compare the main technical routes under one protocol on 129,514 motions, and test the conclusions on a hard subset, under strong pushes, on an unseen motion library, and with a paired cross-simulator audit.
\end{enumerate}

\section{Related Work}\label{sec:related}

\subsection{Large-Scale Motion Tracking: From Model-Free RL to Learned World Models}

Model-free reinforcement learning has long been the dominant approach to whole-body control of legged and humanoid robots. It underlies omnidirectional collision avoidance for legged robots and loco-manipulation on wheel-legged platforms~\cite{r9,r10}, long-horizon humanoid loco-manipulation~\cite{r11}, and parallel training architectures for heterogeneous compute~\cite{r12}. In whole-body motion tracking, UniCon early on tracks thousands of motions on simulated characters with a single low-level controller~\cite{r13}, HOVER distills several humanoid control modes into one policy~\cite{r14}, ASAP achieves agile skills by aligning simulated and real physics~\cite{r15}, SONIC takes motion tracking to larger data and model sizes~\cite{r1}, BFM-Zero obtains a promptable behavioral foundation model with unsupervised reinforcement learning~\cite{r16}, and MimicLite and FlashMimic pursue more efficient general tracking~\cite{r17,r18}. These methods estimate policy gradients from scalar returns alone and do not require a differentiable simulator; they are general and robust. A second route uses first-order gradients through a model: SuperMimic pioneered the finding that one shared differentiable world model can supply first-order policy gradients for a very large set of motions~\cite{r2}. XMimic further raised world-model and policy training throughput with operator compilation and high parallelism~\cite{r7}, and InstantTrack and BlinkMimic 2 contributed effective practices in physics-aware retargeting, residual reference representation, policy weight averaging, and resets at failure locations~\cite{r19,r20}. These works show that learner throughput, reference features, and the start-state distribution strongly affect convergence speed, and we adopt several of their lessons. The tension along this route is between sample efficiency and dynamics fidelity: a world model makes gradients cheap, while their accuracy depends on how well the model fits contact dynamics. We explore a complementary path that differentiates analytic rigid-body dynamics directly, and examine what it yields in global trajectory accuracy and on unseen motions.

\subsection{Differentiable Physics Simulation and First-Order Policy Optimization}

Differentiable simulation backpropagates policy gradients through analytic rigid-body dynamics and requires no fitted transition model. Its tension lies in the time span of the gradient: after long backpropagation through contact-rich dynamics the gradient becomes ill-conditioned, whereas short-window gradients are stable but do not cover consequences beyond the window. SHAC pioneered the combination of short-horizon differentiable trajectory optimization with terminal value estimation, controlling variance while greatly improving sample efficiency~\cite{r21}, and has become the common basis of later short-window methods. For contact-rich humanoid control, $\nabla$Mimic~\cite{r5} and $\nabla$PO~\cite{r6} first compute action gradients along a short window and construct target actions, then regress the policy onto these targets with supervision, reaching high tracking accuracy within a minute-level budget. SAPO instead optimizes closed-loop analytic gradients of a stochastic policy directly in the maximum-entropy framework, using reparameterized sampling to smooth the optimization landscape induced by contact~\cite{r8}. MimicDuo belongs to this direct family and stabilizes the terminal value with classification-based distributional value learning~\cite{r22}. The methods above mainly answer how to compute gradients; this paper focuses on the orthogonal half: from which states the short windows start.

\subsection{Failure Screening and Reuse of Reached States}

On very large motion libraries, where to sample matters as much as how to compute gradients. $\nabla$Mimic already uses periodic policy evaluation to locate falling clips and raises the reset probability of the time window before each fall~\cite{r5}. MimicNow develops this idea into a two-level curriculum in which a world model screens the whole library and a physics engine verifies the candidates, and combines it with reuse of reached states, Thompson sampling, and a mirror-equivariant policy, achieving a breakthrough in long-tail coverage~\cite{r4}. The tension here is between the cost and the fidelity of screening: screening in physics simulation is the most accurate, but the cost of a full-library forward pass makes it hard to run often during training; screening with a world model is cheap, but the resulting states live in a different representation from the physics simulation. MimicDuo inherits failure-driven sampling and state reuse and, using the forward throughput of a specialized engine, moves screening back into the physics simulation itself, so that screened states can directly serve as starting points of backpropagation; self-collision avoidance during training receives analytic gradients from differentiable capsule clearances.

\section{MotrixGrad Differentiable Rigid-Body Dynamics}\label{sec:physics}

Two-horizon training gives the simulator two workloads. Full-library screening is forward-only, and its throughput determines whether it can be repeated during training. Policy updates run forward and backward over a short window, and their memory and latency determine whether they can share one GPU with screening. A general-purpose engine must support arbitrary mechanisms and is hard to specialize structurally for these two workloads; but when thousands of parallel environments share the same Unitree G1 rigid-body model, the joint tree and the sparsity pattern of the matrices are known in advance. GRiD exploits exactly this, generating specialized GPU kernels from a robot description to evaluate rigid-body dynamics and their analytic derivatives in parallel~\cite{r23}. Building on the dynamics formulation of MotrixSim~\cite{r24,r25}, we develop \textbf{MotrixGrad}, a differentiable CUDA solver for the fixed topology of the G1. Full-library screening and policy updates share the same discrete impulse dynamics, and each 20 ms control step consists of four 5 ms physics substeps.

\subsection{Discrete Impulse Balance}

When a humanoid lands, the foot impact changes knee and ankle velocities within one substep, and the actuation torques change with them; if contact and actuation are solved separately, numerical oscillation appears easily at high stiffness. The MuJoCo implicitfast integrator used in our independent evaluation solves the constraint response at the acceleration level and then applies an implicit correction to velocity-dependent forces~\cite{r26}. MotrixGrad instead fixes the configuration geometry at the start of the substep, takes the end-of-step generalized velocity $w$ as the unknown, and solves joint actuation, joint-limit, and ground-contact impulses in one system of nonlinear balance equations:

\begin{equation}\label{eq:1}
F(w)=M(q)(w-v)+h\,c(q,v)-S^{\mathsf T}\Lambda_{\mathrm{PD}}(w)-\Lambda_{\mathrm{lim}}(w)-J_c^{\mathsf T}\Lambda_c(w)=0.
\end{equation}

Here $q,v$ are the generalized configuration and velocity at the start of the step, $M$ is the mass matrix, $c$ collects gravity and Coriolis/centrifugal bias, $h$ is the substep duration, $S$ selects the actuated joints, and $J_c$ is the contact Jacobian. Let $u$ be the joint position target, $K_p,K_d$ the proportional--derivative (PD) gains, and $\tau_{\min},\tau_{\max}$ the torque limits; the $i$-th contact direction is described by a generator $J_i$ of the four-sided friction pyramid, a target velocity $b_i$, and a compliance weight $D_i>0$. The implicit PD actuation impulse with torque saturation and the contact impulse are:

\begin{equation}\label{eq:2}
\Lambda_{\mathrm{PD}}(w)=h\,\operatorname{clip}\!\big(K_p(u-q_j)-(K_d+hK_p)Sw,\ \tau_{\min},\tau_{\max}\big),\qquad \Lambda_{c,i}(w)=D_i[b_i-J_iw]_+.
\end{equation}

where $[x]_+=\max(0,x)$ and $q_j$ denotes the positions of the actuated joints. The actuation impulse depends on the predicted end-of-step joint position $q_j+hSw$, so when a foot strike changes knee and ankle velocities, the actuation torque adjusts within the same solve, and the contact--actuation coupling does not need a smaller step to remain stable. Castro et al. eliminate the contact constraints to write compliant frictional contact as an unconstrained convex problem~\cite{r27}. Our discrete impulse model has a similar structure: when the active constraint set and the torque-saturation state are locally fixed, Eq. (1) is the stationarity condition of a strictly convex piecewise-quadratic objective, and its local Jacobian $K=\partial F/\partial w$ is symmetric positive definite. Because the topology is fixed, the sparsity pattern of $K$ does not change; Newton directions are obtained with a sparse Cholesky factorization, and an exact piecewise-quadratic line search guarantees convergence.

\subsection{Implicit Adjoint Differentiation}

In the backward pass, unrolling and recording the computation graph of every Newton iteration would multiply memory and memory traffic by the number of iterations. We instead differentiate implicitly through the equation that the converged solution satisfies~\cite{r28}: when the active set at the equilibrium is locally constant, given the gradient $\bar w$ of the downstream loss with respect to the end-of-step velocity, one sparse adjoint linear solve propagates the gradient to the inputs $\xi\in\{q,v,u\}$:

\begin{equation}\label{eq:3}
K^{\mathsf T}y=\bar w,\qquad
\bar \xi=-\left(\frac{\partial F}{\partial \xi}\right)^{\mathsf T}y.
\end{equation}

The forward pass therefore stores only the active-set flags and the states needed for reconstruction; the backward pass recomputes $K$ and propagates gradients along the kinematic tree, so backward memory does not grow with the number of Newton iterations. The occasional substep that does not converge contributes no gradient. Measurements of throughput, memory, and gradient accuracy are given in \hyperref[sec:engine]{Section 5.2}.

\section{MimicDuo Training Method}\label{sec:method}

This section first formalizes the problem and its two-horizon decomposition (Section 4.1), and then describes the observation interface of the policy (Section 4.2), policy optimization over the short horizon (Section 4.3), screening and state branching over the long horizon (Section 4.4), the contact-geometry cost and smooth termination boundary used in training (Section 4.5), and the co-design of algorithm and GPU system (Section 4.6). Fig. 2 gives an overview of the training loop: the two horizons share the same dynamics, observations, and history-state representation, and no world model is used.

\begin{figure}[!htbp]
\centering
\includegraphics[width=\linewidth]{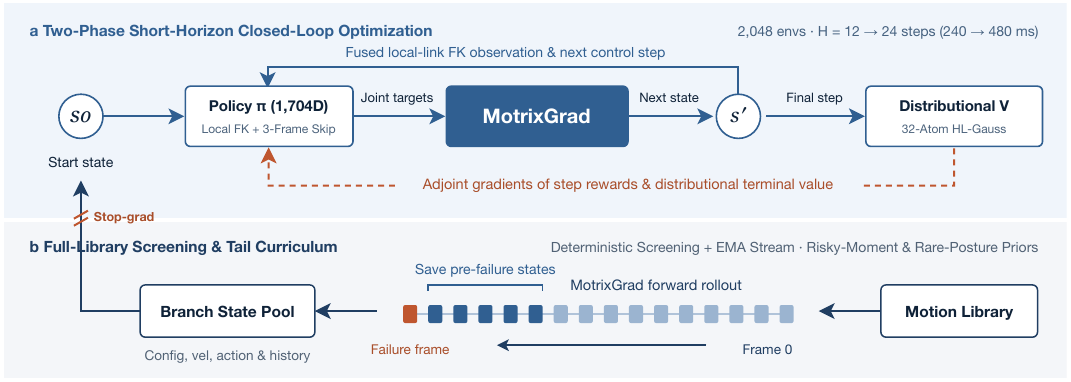}
\renewcommand{\thefigure}{2}\renewcommand{\theHfigure}{F2}
\caption{\textbf{The two-horizon training loop on one differentiable physics engine.} (a) Short horizon: from a start state, the policy is unrolled in closed loop over a short window, and the gradients of the per-step rewards and of the distributional terminal value are backpropagated through the physics simulation to the policy parameters. (b) Long horizon: a deterministic policy executes each full motion forward from frame 0; the states actually reached before instability, with their proprioceptive history, enter the branch-state pool and become new start states for the short windows. Gradients are stopped when states are passed across windows.}\label{fig:2}
\end{figure}

\subsection{Problem Formulation and Two-Horizon Decomposition}

\textbf{State, action, and dynamics.} The motion library contains $N$ reference clips; clip $i$ has $L_i$ frames and provides a reference state sequence $\hat s^{\,i}_{0},\dots,\hat s^{\,i}_{L_i-1}$ at 50 Hz. The robot state $s_t$ at control step $t$ consists of the generalized configuration and velocity $(q_t,v_t)$, the previous action, and the reference frame index. The policy $\pi_\theta(a_t\mid o_t)$ maps an observation $o_t$ to an action $a_t\in\mathbb R^{29}$, a position residual for the 29 joints; scaled by a diagonal matrix $A$ and added to the reference joint positions of the next frame, it forms the PD target $u_t=\hat q_{j,t+1}+Aa_t$. The transition $s_{t+1}=f(s_t,a_t)$ is given by four MotrixGrad physics substeps (Eq. (1)) and is differentiable in $s_t$ and $a_t$. The observation $o_t$ contains only quantities available on the real robot (Section 4.2).

\textbf{Objective.} The policy runs in closed loop from frame 0 of clip $i$ until the clip ends or a fall terminates it (criteria in Section 5.1). Let $T_i\le L_i-1$ be the number of steps survived, $r_{i,t}$ the per-step tracking reward, and $r_{\max}$ its upper bound. The library-level normalized return is

\begin{equation}\label{eq:4}
\mathcal R(\theta)=\frac{1}{N}\sum_{i=1}^{N}\frac{1}{r_{\max}\,(L_i-1)}\sum_{t=1}^{T_i}r_{i,t}.
\end{equation}

An early fall shortens the sum in the numerator while the denominator stays fixed, so $\mathcal R$ reflects both tracking error and mid-clip failure. Training aims to maximize $\mathcal R(\theta)$ and to make the failure set $\mathcal I(\theta)=\{i:T_i<L_i-1\}$ empty. The difficulty is one of time scales: $L_i$ reaches thousands of steps, while backpropagation through $f$ is stable over a few tens of steps.

\textbf{Two-horizon decomposition.} MimicDuo splits this problem into two subproblems that share $f$. The long horizon is forward-only: with the parameter snapshot $\theta^-$ of the latest screening, the deterministic policy $\mu_{\theta^-}$ (the mean action of $\pi_{\theta^-}$) executes each clip from frame 0, giving trajectories $s^{\,i}_t(\theta^-)$; the states of failing clips within a look-back window $\Delta$ before the fall are collected into the branch-state pool $\mathcal B$. The short horizon takes gradients only within a window of length $H$: start states are sampled from the distribution $\rho_{\mathcal B}$ determined by $\mathcal B$, and the $H$-step closed-loop objective $\mathcal J_H$ (Eq. (6)) is maximized:

\begin{equation}\label{eq:5}
\mathcal B(\theta^-)=\big\{s^{\,i}_t(\theta^-):\ i\in\mathcal I(\theta^-),\ T_i-\Delta\le t<T_i\big\},\qquad \max_{\theta}\ \mathbb E_{s_0\sim\rho_{\mathcal B}}\big[\mathcal J_H(\theta;s_0)\big].
\end{equation}

The start-state distribution $\rho_{\mathcal B}$ is a mixture of the branch-state pool, prior samples on the reference trajectories, and continuing state streams (Section 4.4). It depends on the policy only through the snapshot $\theta^-$ and is treated as a constant in differentiation; it is refreshed by the next screening pass, not by gradients. In other words, what crosses the long horizon is the state: $s_0$ already carries the drift accumulated over the preceding seconds, the gradient needs to cover only the $H$ steps from $s_0$ to the instability, and the return beyond the window is estimated by a value network (Section 4.3). The decomposition holds provided that screening is cheap enough to repeat as $\theta$ is updated, and that the states in $\mathcal B$ can serve, without conversion, as starting points of backpropagation through $f$; this is the purpose of the engine design in Section 3.

\subsection{A Deployable Observation Interface}

The policy must eventually run on the real robot, so the observation $o_t$ may contain only quantities available on board; at the same time, a single frame of joint angles cannot distinguish different motions that pass through similar poses, such as a squat and a jump takeoff. Amadio and Mingo Hoffman systematically study how the motion-command representation, observation history, and action parameterization affect tracking on the Unitree G1~\cite{r29}. Building on this, our observation has four parts: a 10-frame proprioceptive history (joint positions and velocities, base angular velocity, projected gravity, and the previous action); the orientation error of the pelvis relative to the reference; the positions and 6D rotations~\cite{r30} of the tracked bodies in the pelvis frame, obtained from joint-encoder readings by forward kinematics (FK), with their deviations from the reference; and 8 future reference frames spaced from dense to sparse, up to 0.88 s ahead. The local rigid-body kinematics term uses no privileged simulation quantity, yet gives the policy direct access to limb positions in Cartesian space.

The future reference frames are compressed by a small encoder into a global look-ahead feature. High-frequency turns of a motion, however, are concentrated in the nearest frames and tend to be smoothed by the bottleneck, so we also feed the 3 nearest reference targets directly into the input layer of the policy (ablation in Section 5.6). The value network is used only in training and can be asymmetric~\cite{r31}: besides what the policy sees, it receives privileged states such as root and per-body tracking errors and the dynamics-randomization parameters, which lowers the variance of the terminal value estimate. Dimensions and network architecture are listed in \hyperref[sec:appendix]{Appendix A}.

\subsection{Short Horizon: Maximum-Entropy Analytic Policy Gradients and a Distributional Value}

The short horizon answers one question: given a start state that is already off the reference, how to pull it back with as little computation as possible. $\nabla$Mimic~\cite{r5} and $\nabla$PO~\cite{r6} use a two-stage update that first constructs target actions from action gradients and then regresses a deterministic policy onto them. We follow maximum-entropy analytic policy optimization (SAPO~\cite{r8}): through a reparameterized Gaussian policy, physics gradients reach the policy parameters directly, without target actions as an intermediate quantity; entropy regularization keeps the policy exploring near contact switches and makes the gradient smoother. Starting from $s_0$, within the window and before any termination, the policy maximizes

\begin{equation}\label{eq:6}
\mathcal J_H(\theta;s_0)=\mathbb E_{\pi_\theta}\!\left[\sum_{k=0}^{H-1}\gamma^k\big(\tilde r_k-\alpha\log\pi_\theta(a_k\mid o_k)\big)+\gamma^H V_\phi(s_H)\right].
\end{equation}

where $\gamma$ is the discount factor, $\alpha$ is an adaptive entropy temperature, and $V_\phi$ is the value network's estimate of the return beyond the window. $\tilde r_k$ is the per-step reward of the policy objective, namely the tracking reward $r_k$ with the geometric and boundary costs of Section 4.5 (Eq. (7)). These two costs act on the policy through analytic gradients alone; the learning target of the value network and the running rescaling of the reward both use the tracking reward $r_k$, so the range of the value does not change with the cost weights. Once a trajectory terminates in a fall, the terminal value is set to zero and no gradient crosses the termination boundary.

\textbf{Distributional value.} The quality of the terminal value determines whether a short-window gradient reflects consequences beyond the window. In mixed batches over 100,000 heterogeneous motions, the return distribution is heavy-tailed: a few falling samples have returns far below the rest, and they easily dominate the gradient of a scalar regression. We adopt the histogram loss~\cite{r32} and, following value classification~\cite{r22}, represent the return target as a Gaussian soft label over fixed bins (HL-Gauss). With bin centers $\nu_m$ and predicted bin probabilities $p_{\phi,m}$, the value is the expectation $V_\phi(s)=\sum_m p_{\phi,m}(s)\,\nu_m$. The terminal value in Eq. (6) uses the average of two target networks, whereas the TD($\lambda$) target of the value networks themselves takes the smaller of the two. The gradient of the cross-entropy loss is bounded in magnitude, so extreme samples do not dominate the update; the expectation is continuously differentiable in its input and provides a smooth terminal gradient to the policy.

\textbf{Window length and weight averaging.} The window length $H$ trades speed against reach. A short window makes each update cheaper and the gradient path shorter, which suits the early phase of training when widespread falling must be overcome quickly; but the window has to cover the mechanical response of one foot exchange and landing unload, otherwise the gradients related to contact recovery are truncated. Training therefore starts with a shorter window and then switches to a 0.48 s window (the lower bound is analyzed experimentally in Section 5.6). Delivery and evaluation use an exponential moving average (EMA) of the policy parameters; the averaging coefficient decreases during training, so that early averaged weights keep up with a fast-changing policy and late averaged weights are smooth, and stopping at any time yields a usable policy. The schedules are given in \hyperref[sec:appendix]{Appendix A}.

\subsection{Long Horizon: Full-Library Screening and Branching from Pre-Failure States}

The long horizon decides where the short windows start. For a fall that appears after seconds of drift during a turn, a cross step, or a landing, resetting the robot to the reference pose near the falling frame erases the accumulated deviation, and the policy does not learn to recover from the states it actually deviates into. MimicDuo uses the low cost of forward rollouts in the engine to store, along fully executed trajectories, the generalized configuration, velocity, previous action, reference frame index, and proprioceptive history, and passes them to the short windows through three components:

\begin{enumerate}
\item \textbf{Offline priors.} Before the first screening pass there is no failure evidence. We build a prior sampling table from the kinematic features of the library itself (risky moments such as fast turns and aerial flips) and from the rarity of poses, so that training covers difficult dynamic regimes from the start.
\item \textbf{Incremental full-library screening.} Periodically during training, the deterministic policy executes motions from frame 0. Each pass screens one shard of the library, so that a few passes cover all of it, and every pass rechecks the known failing clips and the clips close to the termination boundary. Failure evidence is accumulated by time position within each clip, and Thompson sampling selects the branch points. When the number of failures in the library becomes very small, sampling widens to a larger set of the hardest clips instead of concentrating on the few that still fail, so that the remaining long-tail clips do not degrade for lack of training.
\item \textbf{Continuing state streams and reset perturbations.} A portion of the parallel environments is not reset and keeps advancing under the EMA policy, which brings the distribution of training start states close to the one the policy induces at deployment; at resets, push perturbations of gradually increasing magnitude are injected to widen the recovery margin.
\end{enumerate}

These components and short-window differentiation form a closed loop: each correction unrolls one short window, and the next screening pass, starting again from the first frame, tests on the whole closed-loop trajectory whether the correction worked and returns newly exposed pre-failure states to the pool.

\subsection{Differentiable Contact Geometry and a Smooth Termination Boundary}

Self-collision and fall termination are both discontinuous events, and a short-window gradient needs a signal before they happen. Differentiable collision detection can provide geometric gradients before contact; DCOL, for example, solves for the minimum common scale factor at which two convex primitives touch~\cite{r33}. We take a lighter approach: during training MotrixGrad solves foot--ground contact, and between body parts it solves no contact impulses but builds a cost $C_{\mathrm{sc}}$ from capsule clearances. The legs, which collide most easily in cross steps and fast running, use a wider fixed margin; the other candidate pairs take the clearance of the reference pose itself as the target. This asymmetric design gives a repulsive gradient before the legs approach each other, without penalizing close poses that the reference motion itself requires (such as folded arms or squats). The cost acts on geometric clearance alone, and the behavior of the policy under real contact forces is tested by independent evaluation, which is why we use evaluation with body self-collision forces as the primary measure.

Fall termination is decided by the pelvis height deviation $d_z=|z-\hat z|$ and the vertical-direction deviation $d_g=|g_z-\hat g_z|$, where $z$ is the pelvis height, $g_z$ is the vertical component of the gravity direction in the pelvis frame, and hatted quantities come from the reference. The rollout terminates when either deviation exceeds its threshold $d_i^{\max}$. This is a hard boundary: before crossing it there is no gradient, and after crossing it the trajectory has ended. The shared reward keeps the near-threshold quadratic penalty of $\nabla$Mimic~\cite{r5}, and we add a smooth survival cost along the two boundaries:

\begin{equation}\label{eq:7}
\begin{aligned}
\psi_i(d_i)&=\frac{\sigma\big((d_i^{\max}-d_i)/\kappa_i\big)}{\sigma\big(d_i^{\max}/\kappa_i\big)},\quad i\in\{z,g\},\\
\tilde r_k&=r_k-C_{\mathrm{sc},k}-\beta\big(1-\psi_z\psi_g\big).
\end{aligned}
\end{equation}

where $\sigma$ is the logistic function, $\kappa_i$ a smoothing temperature, and $\beta$ a weight. $\psi_i$ equals 1 at zero deviation and decreases smoothly as the deviation approaches the threshold, so that trajectories near a fall but still recoverable receive gradients early. The geometric and survival costs enter the policy objective alone and not the learning target of the value network (Section 4.3). These costs, together with observation noise, reset noise, ground-friction randomization, soft joint limits, and an action-rate penalty, make up the training configuration (values in \hyperref[sec:appendix]{Appendix A}); independent evaluation always uses one common evaluation reward without these training-specific terms.

\subsection{Co-Design of Algorithm and GPU System}

With a minute-level budget on one GPU, algorithm structure and hardware execution cannot be considered separately. The wall-clock time of one training iteration has four parts: forward and backward physics over $H$ steps, forward and backward passes of the policy and value networks, the optimizer update, and full-library screening amortized over iterations; there is also a one-time startup cost before training. The physics part is handled by the engine of Section 3, while algorithmic components such as local kinematics observations, direct target inputs, and the distributional value head add computation to the network and optimizer parts. The power limit of a single GPU is fixed, and once the GPU is near full load, overlapping more computation in parallel yields no additional effective compute. We therefore follow one principle: remove unnecessary arithmetic first, before adding parallelism.

\textbf{Turning left--right mirror symmetry into block-diagonal computation.} A humanoid is left--right symmetric in morphology, and the mirror image of a motion is again a valid motion. SE-Policy imposes left--right reflection equivariance on the policy and reflection invariance on the value network for humanoid velocity tracking~\cite{r34}. We use the same symmetry to reduce the computation of linear layers. Let $P,Q$ be the left--right reflection permutation matrices of the input and output of a linear layer; an equivariant weight satisfies $QW=WP$. Since $P^2=I$ and $Q^2=I$, the input and output spaces each decompose orthogonally into an even (reflection-invariant) and an odd (sign-flipping) subspace that do not couple; with the columns of orthogonal matrices $U_{\rm in},U_{\rm out}$ as the symmetric basis, an equivariant linear layer becomes block diagonal:

\begin{equation}\label{eq:8}
U_{\rm out}^{\mathsf T}WU_{\rm in}=
\begin{bmatrix}W_+&0\\0&W_-\end{bmatrix}.
\end{equation}

Three system principles follow. \textbf{First, symmetry runs through the whole computation path.} The hidden layers of the policy and value networks compute the two half-width blocks $W_+$ and $W_-$ directly in the symmetric basis, roughly halving multiply-adds and memory traffic; the value output is mirror-invariant and satisfies $W_-\equiv 0$, so its output head computes the even subspace alone; and the orthogonalization and preconditioning of the NorMuon optimizer~\cite{r35} are likewise carried out within each symmetric block. \textbf{Second, numerical precision is chosen by whether error accumulates.} Full-library screening is an autoregressive rollout of thousands of steps, in which quantization error accumulates along the trajectory and can change termination decisions, so screening and policy inference keep higher precision; lower precision is used solely for intermediate quantities that take no part in gradients and are not autoregressive. \textbf{Third, the cost of the long horizon is amortized incrementally.} Screening proceeds shard by shard and reuses a warmed compilation cache, the motion library is loaded by memory mapping, and the curriculum sampling table is precomputed, so that startup and the first screening pass both take far less time than one complete sweep of the library.

On the physics side, MotrixGrad maps one simulation environment to one warp and packs the G1 mass matrix into a fixed sparse lower-triangular storage, which keeps the forward workspace of each environment small. These implementations are equivalent to the naive ones within numerical tolerance, and kernel profiling and tuning were assisted by NVIDIA Kernel Design Agents~\cite{r36}. Per-component timing, power, and equivalence checks are given in \hyperref[sec:systemdata]{Appendix B}, and the overall throughput and memory of the training loop in \hyperref[sec:engine]{Section 5.2}.

\section{Experimental Results}\label{sec:results}

\subsection{Evaluation Protocol and Metrics}\label{sec:protocol}

\textbf{Motion library, platform, and timing.} All main experiments use the 129,514 BONES-SEED clips that match the public MimicNow index~\cite{r4}. Every clip is executed in full from frame 0, with no initial-pose correction for any method. The main platform is a single RTX 5090 with three random seeds by default; methods whose peak training memory exceeds 32 GB run on a single RTX 6000D and are marked \textdagger{} in figures and tables. Training time is always the end-to-end wall-clock time from process start to the completed write of the weight file, and each method is evaluated with the weights it would deploy.

\textbf{Independent simulator and self-collision.} All policies are moved out of their training engines and evaluated in MuJoCo-Warp 4.1.0 at 50 Hz control with 5 ms substeps. There are two settings: scON enables self-collision contact forces between body parts, and scOFF detects self-collision without applying contact forces. The limbs of a real robot cannot pass through each other, so the main text uses scON, and scOFF results serve for comparison with work that reports that setting alone. The self-contact rate is the fraction of executed steps with at least one pair of bodies in self-contact. Protocol differences among baselines are stated here once. The MimicNow paper applies an initial-pose correction, in its native Newton simulator, to clips with insufficient initial leg clearance; our evaluation does not, and the returns of its official weights differ by at most 0.0004 across the two protocols and three simulators (\hyperref[sec:baselines]{Table A2}). XMimic-v4 is trained without a self-collision constraint. $\nabla$Mimic uses its v0.2 release, and Section 5.4 adds a version ported to MotrixGrad.

\textbf{Metrics.} The normalized return follows Eq. (4). The per-step evaluation reward sums position, orientation, linear-velocity, and angular-velocity tracking terms over 14 tracked bodies and root position and orientation terms, minus action-rate and joint-limit costs, with upper bound $r_{\max}=0.1$. The mean per-joint position error (MPJPE) is the mean Euclidean distance over the origins of the 14 tracked bodies: local MPJPE first aligns the horizontal root position and yaw of robot and reference and reflects pose accuracy; global MPJPE applies no alignment, includes accumulated root translation and yaw deviation, and reflects trajectory accuracy. A clip that terminates early contributes its surviving frames alone, so position error should be read together with the failure count.

\textbf{Failure criteria.} Under the standard criterion, a clip fails if $d_z>0.25\,\mathrm m$ or $d_g>0.8$ at any step ($d_z,d_g$ are defined in Section 4.5). The strict criterion additionally requires that the full 3D root-orientation error exceed $57^\circ$ for at most 10 steps in total. Unless stated otherwise, failure counts and "zero failures" in this paper refer to the standard criterion and include mirrored clips; failure counts over several seeds are given as means.

\subsection{Throughput, Memory, and Gradient Accuracy of MotrixGrad}\label{sec:engine}

Two-horizon training rests on two premises: the full-library forward pass is fast enough, and the short-window backward pass uses little enough memory. Fig. 3 and Table 1 compare MotrixGrad, NablaEngine, and MuJoCo-Warp on two GPUs. At 16,384 parallel environments on an RTX 5090, the forward throughput of MotrixGrad is \textbf{6.67} million environment steps per second, \textbf{5.2$\times$} that of MuJoCo-Warp; the peak memory of the full forward and backward pass is \textbf{0.74 GiB}, under 30\% of NablaEngine's, and it hardly grows with the number of environments. The first property allows full-library screening to run periodically during training, and the second allows it to share one GPU with short-window backpropagation.

\begin{figure}[!htbp]
\centering
\includegraphics[width=\linewidth]{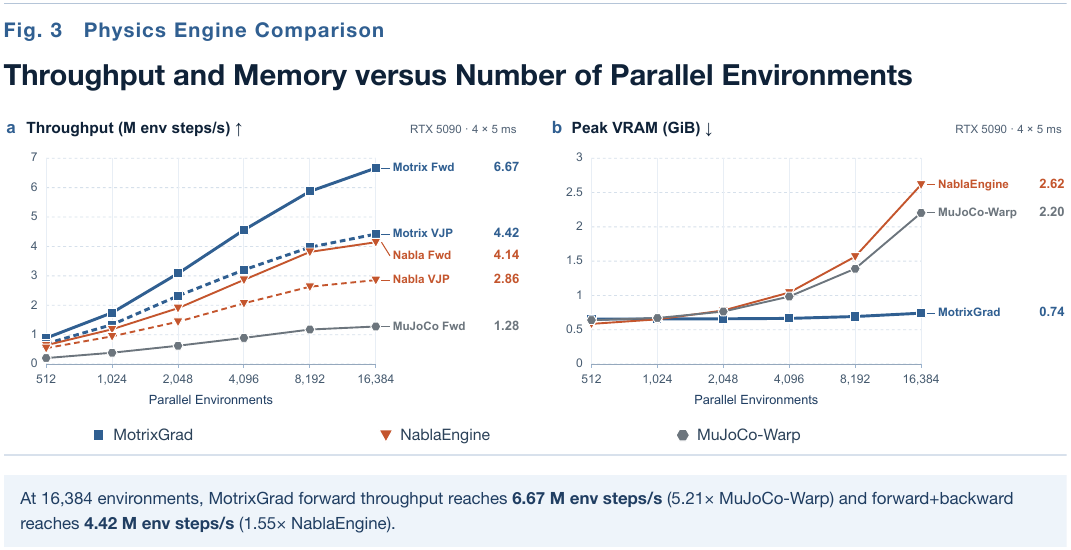}
\renewcommand{\thefigure}{3}\renewcommand{\theHfigure}{F3}
\caption{\textbf{Throughput and peak memory of the physics engines at different numbers of parallel environments.} Throughput is in million environment steps per second (M env steps/s); one environment step is one 20 ms control period, and substeps and backward passes are not counted again. Left: solid lines are forward-only rollouts, dashed lines are the full forward and backward pass with state recording (neural networks excluded). Right: peak memory of the forward and backward pass; MuJoCo-Warp is measured forward-only.}\label{fig:3}
\end{figure}

At 16,384 parallel environments on RTX 5090, enlarging the substep from 5 ms to 10 ms increases MotrixGrad forward throughput from \textbf{6.67} to \textbf{12.98 M env steps/s}, while median action-gradient error against double-precision MuJoCo finite differences rises from 6.37\% to 12.29\%. All main experiments use 5 ms substeps.

\begin{table}[!htbp]
\centering\footnotesize
\renewcommand{\thetable}{1}\renewcommand{\theHtable}{T1}
\caption{Microbenchmark at 16,384 parallel environments with 4 $\times$ 5 ms substeps. Throughput is in M env steps/s, per-batch latency in ms, and memory in GiB; three independent processes each run 10 warm-up and 40 timed steps, and we report the median of medians. Total latency covers the recorded forward pass and the backward pass; individual passes are timed separately.}\label{tab:1}
\vspace{2pt}
\begin{adjustbox}{max width=\linewidth}
\begin{tabular}{@{}lcccccccc@{}}
\toprule
\textbf{Engine} & \textbf{RTX} & \textbf{Fwd Rate $\uparrow$} & \textbf{VJP Rate $\uparrow$} & \textbf{Fwd ms $\downarrow$} & \textbf{Bwd ms $\downarrow$} & \textbf{Total ms $\downarrow$} & \textbf{Fwd GiB $\downarrow$} & \textbf{VJP GiB $\downarrow$} \\
\midrule
\rowcolor{rowours}MotrixGrad & 5090 & 6.67 & 4.42 & 2.458 & 1.227 & 3.706 & 0.656 & 0.742 \\
NablaEngine & 5090 & 4.14 & 2.86 & 3.954 & 1.833 & 5.737 & 1.615 & 2.615 \\
MuJoCo-Warp 4.0.1 & 5090 & 1.28 & --- & 12.813 & --- & --- & 2.203 & --- \\
\rowcolor{rowours}MotrixGrad & 6000D & 5.06 & 3.46 & 3.236 & 1.577 & 4.731 & 0.639 & 0.725 \\
NablaEngine & 6000D & 3.52 & 2.38 & 4.658 & 2.114 & 6.877 & 1.576 & 2.576 \\
MuJoCo-Warp 4.1.0 & 6000D & 1.28 & --- & 12.846 & --- & --- & 2.143 & --- \\
\bottomrule
\end{tabular}
\end{adjustbox}
\end{table}

In the complete training loop, the end-to-end throughput including startup, full-library screening, and weight saving is \textbf{1.81 M env steps/s} (environment steps count differentiable short-window rollouts alone, excluding the forward steps of full-library screening and of the continuing state streams), and peak training memory is 19.1 GiB, compared with 26.3 GiB for XMimic-v6, so MimicDuo runs on consumer GPUs with 24--32 GB. The timing breakdown of startup, screening, and a single iteration is given in \hyperref[sec:systemdata]{Appendix B}.

\subsection{Full-Library Convergence: From 85 Seconds to 15 Minutes}

MimicDuo weights can be delivered at any time during training, so instead of comparing results at one fixed time we report the full evolution of a single training run from a few tens of seconds to 15.3 minutes (Fig. 4, Tables 2 and 4), against XMimic-v6, the fastest world-model baseline to date (delivered in about 86 s), and baselines with a 15-minute budget. The run is not tuned for any particular time budget.

\begin{figure}[!htbp]
\centering
\includegraphics[width=\linewidth]{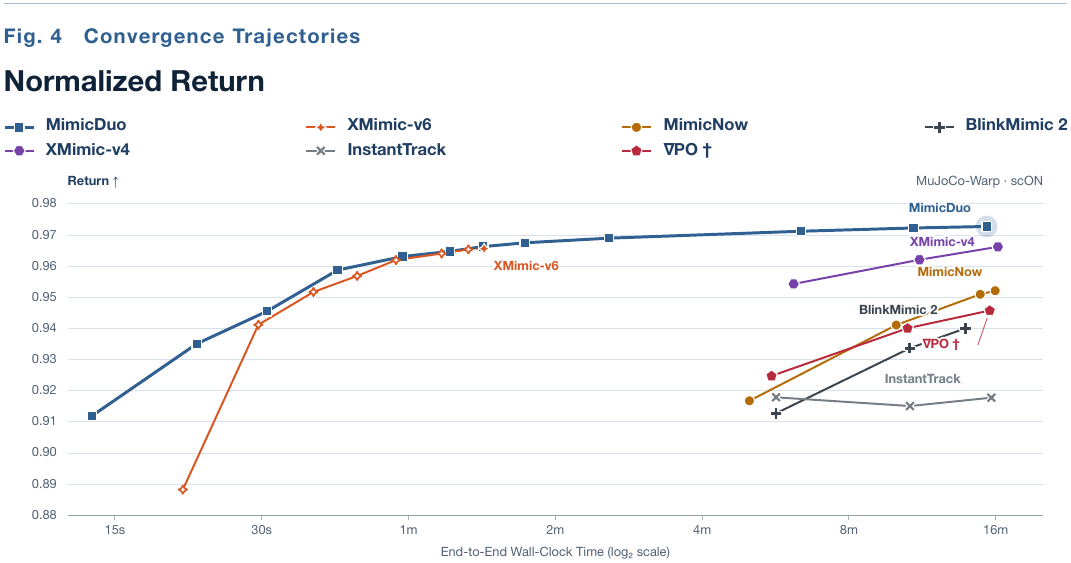}
\renewcommand{\thefigure}{4}\renewcommand{\theHfigure}{F4}
\caption{\textbf{Convergence trajectories of all methods on 129,514 motions (single RTX 5090).} The horizontal axis is end-to-end wall-clock time. Hollow markers are single seeds and filled markers are means of 2--3 seeds. \textdagger{} denotes RTX 6000D.}\label{fig:4}
\end{figure}

\textbf{Comparison with the fastest world-model baseline at equal time.} XMimic-v6 delivers its weights at about 86 s, and the same MimicDuo run has a checkpoint there; the two times differ by 0.3 s and can be regarded as equal. At this point the scON return of MimicDuo is \textbf{0.9663} (0.9656 for XMimic-v6) and its global MPJPE is \textbf{67.6 mm} (71.3 mm for XMimic-v6), with fewer failures and a lower self-contact rate, while local MPJPE is essentially level between the two. After about 18 more seconds, all five metrics listed in Table 2 are better than those of XMimic-v6. This shows that physics gradients combined with branching from pre-failure states reach the full-library quality of world-model methods within the first one or two minutes of training, with an additional gain in global trajectory accuracy; on an unseen motion library the advantage of this early checkpoint is larger (Section 5.7).

\begin{table}[!htbp]
\centering\footnotesize
\renewcommand{\thetable}{2}\renewcommand{\theHtable}{T2}
\caption{\textbf{Main table: full-library tracking results with body self-collision forces enabled (scON; 129,514 motions; main platform: single RTX 5090).} Time is end-to-end wall-clock time from process start to the completed weight write. The two MimicDuo rows come from the same training run: the 85 s row matches the delivery time of XMimic-v6, and the other row is at 15.3 min. Errors are in mm; \textdagger{} denotes RTX 6000D.}\label{tab:2}
\vspace{2pt}
\begin{adjustbox}{max width=\linewidth}
\begin{tabular}{@{}lccccccccc@{}}
\toprule
\textbf{Method} & \textbf{Warm E2E} & \textbf{Setup (W/C)} & \textbf{n} & \textbf{Return $\uparrow$} & \textbf{Fails $\downarrow$} & \textbf{Strict SR $\uparrow$} & \textbf{Local MPJPE $\downarrow$} & \textbf{Global MPJPE $\downarrow$} & \textbf{SC Rate $\downarrow$} \\
\midrule
\rowcolor{rowsub}MimicDuo (85 s) & 1:25 & 5s / 14s & 3 & 0.9663 & 0.7 & 99.997\% & 17.99 & 67.63 & 0.32\% \\
\rowcolor{rowours}MimicDuo & 15:19 & 5s / 14s & 3 & 0.9728 & 0.0 & 99.999\% & 16.03 & 49.50 & 0.29\% \\
XMimic-v6 & 1:26 & 15s / --- & 3 & 0.9656 & 1.7 & 99.996\% & 17.82 & 71.27 & 0.35\% \\
MimicNow & 15:57 & 81s / 540s & 3 & 0.9521 & 1.3 & 99.974\% & 24.01 & 84.90 & 0.39\% \\
MimicNow (Official) & 14:52 & 60s / 540s & 3 & 0.9536 & 0.0 & 99.980\% & 23.69 & 82.79 & 0.38\% \\
XMimic-v4 & $\approx$ 16:10 & 70s / 454s & 2 & 0.9662 & 49.5 & 99.956\% & 15.80 & 70.95 & 11.95\% \\
BlinkMimic 2 & $\approx$ 13:53 & 40s / 45s & 3 & 0.9401 & 114.0 & 99.850\% & 21.79 & 102.92 & 12.93\% \\
InstantTrack & $\approx$ 15:40 & 40s / 45s & 3 & 0.9178 & 316.0 & 99.623\% & 25.29 & 109.10 & 14.09\% \\
$\nabla$PO \textdagger{} \textdagger{} & $\approx$ 15:33 & 33s / 38s & 3 & 0.9458 & 60.0 & 99.910\% & 20.21 & 92.04 & 9.90\% \\
\bottomrule
\end{tabular}
\end{adjustbox}
\end{table}

\textbf{Training on to 15.3 minutes.} After the early checkpoints, all metrics continue to improve (Table 4). At 15.3 min the scON return rises to \textbf{0.9728}, the highest in Table 2, and all three seeds have zero failures in the three evaluations, MuJoCo-Warp scON, scOFF, and MotrixGrad; local and global MPJPE fall to \textbf{16.0 mm} and \textbf{49.5 mm}, and the self-contact rate is the lowest in the table. Global MPJPE is about 30\% below XMimic-v6 and about 40\% below MimicNow. The local MPJPE of XMimic-v4 is essentially level with ours; it is trained without a self-collision constraint, and its self-contact rate under scON is more than an order of magnitude higher. This difference comes from different training objectives: MimicDuo satisfies the self-collision constraint at the same local accuracy.

\begin{table}[!htbp]
\centering\footnotesize
\renewcommand{\thetable}{4}\renewcommand{\theHtable}{T4}
\caption{\textbf{Results of a single MimicDuo training run at successive checkpoints (129,514 motions, single RTX 5090, three seeds).} Time is end-to-end wall-clock time from process start to the completed weight write, also given as a multiple of the XMimic-v6 delivery time (85.7 s).}\label{tab:4}
\vspace{2pt}
\begin{adjustbox}{max width=\linewidth}
\begin{tabular}{@{}lcccccccc@{}}
\toprule
\textbf{Milestone (Solo RTX 5090, n = 3)} & \textbf{E2E Wall} & \textbf{vs. XMv6} & \textbf{Updates} & \textbf{scON Ret $\uparrow$} & \textbf{scON Fails $\downarrow$} & \textbf{scOFF Fails $\downarrow$} & \textbf{Local / Global $\downarrow$} & \textbf{scON SC $\downarrow$} \\
\midrule
XMimic-v6 & 85.7 s & 1.000$\times$ & 1,150 & 0.9656 & 1.7 & 1.7 & 17.82 / 71.27 & 0.35\% \\
MimicDuo (58 s) & 58.3 s & 0.680$\times$ & 3,000 & 0.9631 & 6.7 & --- & 19.16 / 77.97 & 0.32\% \\
MimicDuo (73 s) & 72.9 s & 0.850$\times$ & 3,500 & 0.9648 & 2.3 & --- & 18.70 / 72.49 & 0.32\% \\
MimicDuo (84 s) & 83.8 s & 0.978$\times$ & 3,950 & 0.9662 & 0.0 & --- & 18.06 / 67.93 & 0.32\% \\
\rowcolor{rowsub}MimicDuo (85 s) & 85.4 s & 0.996$\times$ & 4,000 & 0.9663 & 0.7 & 0.0 & 17.99 / 67.63 & 0.32\% \\
\rowcolor{rowsub}MimicDuo (104 s \textperiodcentered{} 5/5) & 103.8 s & 1.211$\times$ & 4,700 & 0.9675 & 0.7 & --- & 17.55 / 64.82 & 0.32\% \\
MimicDuo (2.6 min) & 154.6 s & 1.803$\times$ & 6,500 & 0.9690 & 0.3 & --- & 17.03 / 60.75 & 0.32\% \\
MimicDuo (6.4 min) & 382.2 s & 4.46$\times$ & 15,000 & 0.9712 & 0.0 & --- & 16.38 / 54.20 & 0.30\% \\
MimicDuo (10.8 min) & 650.9 s & 7.59$\times$ & 25,000 & 0.9723 & 0.3 & --- & 16.18 / 51.22 & 0.30\% \\
\rowcolor{rowours}MimicDuo (Full 15.3 min) & 919.4 s & 10.73$\times$ & 35,000 & 0.9728 & 0.0 & 0.0 & 16.03 / 49.50 & 0.29\% \\
\bottomrule
\end{tabular}
\end{adjustbox}
\end{table}

\subsection{Longer Training Budgets and the Reach of Short-Window Gradients}\label{sec:nabla}

The previous section compares results within 16 minutes. Fig. 5 extends the time axis to 60 minutes (scOFF setting; each method trains to the end of its own schedule) to show how each route behaves with more training compute.

\begin{figure}[!htbp]
\centering
\includegraphics[width=\linewidth]{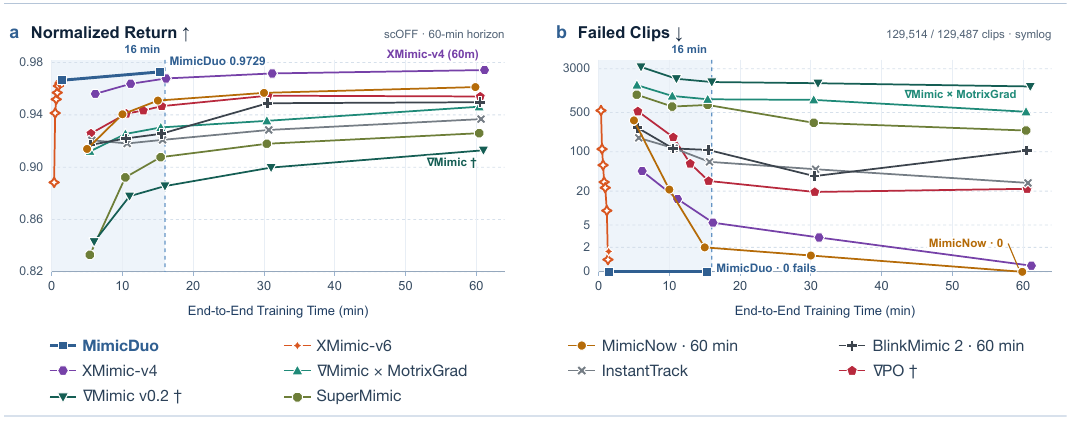}
\renewcommand{\thefigure}{5}\renewcommand{\theHfigure}{F5}
\caption{\textbf{Return and failure count over a 60-minute time axis (scOFF).} The light-blue band marks the first 16 minutes. MimicDuo and XMimic-v6 are three-seed trajectories on 129,514 motions; the 60-minute baselines keep the 129,487-clip catalog of their long-schedule evaluation, and on the intersection of the two catalogs the returns differ by less than 0.0001. \textdagger{} denotes RTX 6000D; all others use a single RTX 5090. The failure axis is linear from 0 to 2 and logarithmic above 2.}\label{fig:5}
\end{figure}

The return of every method improves with training compute, but the time needed to reach a given level differs widely: the scOFF return of MimicDuo at 15.3 min is \textbf{0.9729}, close to the 0.9743 of XMimic-v4 after 60 minutes and above the 0.9612 at 60 minutes of MimicNow, which also reaches zero failures. XMimic-v4 is trained without a self-collision constraint.

The comparison with $\nabla$Mimic shows how far short-window gradients reach. $\nabla$Mimic completes training on long LAFAN1 motions in about 5 minutes~\cite{r5}, demonstrating the training efficiency of differentiable simulation. To see how it behaves on a 100,000-clip library, we run two $\nabla$Mimic configurations on BONES-SEED: one with its original NablaEngine, the other ported to MotrixGrad. After 60 minutes of training (Table A3), the ported configuration has a local MPJPE of \textbf{16.1 mm}, on par with MimicDuo, and an average of \textbf{515.5} failing motions over the library. Short-window physics gradients are thus sufficient to bring pose error to the same level as ours, while long-tail instabilities need a separate mechanism to be found; in MimicDuo this role is played by full-library screening, prior curricula, and branching from pre-failure states. The ported configuration and MimicDuo also differ in how the policy is updated: two-stage regression onto target actions with a scalar value in the former, direct maximum-entropy analytic gradients with a distributional value in the latter. The two $\nabla$Mimic configurations in turn differ at once in engine, GPU, and weight averaging. These are therefore system-level comparisons, and the effect of each design element is given by the ablations in Section 5.6.

\subsection{Results without Self-Collision Forces, the Time--Quality Frontier, and Global Trajectory Accuracy}

For comparison with work evaluated in the scOFF setting alone, Table 3 reports scOFF results of all 12 configurations on the same library. The conclusions are unchanged without self-collision forces: the 85 s and 15.3 min checkpoints of MimicDuo have zero failures on all three seeds, and the global MPJPE at 15.3 min is \textbf{49.4 mm}, the lowest of all methods.

\begin{table}[!htbp]
\centering\footnotesize
\renewcommand{\thetable}{3}\renewcommand{\theHtable}{T3}
\caption{\textbf{Supplementary comparison without body self-collision forces (scOFF; 129,514 motions; same weights as Table 2).} Three baselines that have 15-minute scOFF results alone are added ($\nabla$Mimic $\times$ MotrixGrad, $\nabla$Mimic v0.2, SuperMimic). Errors are in mm; \textdagger{} denotes RTX 6000D.}\label{tab:3}
\vspace{2pt}
\begin{adjustbox}{max width=\linewidth}
\begin{tabular}{@{}lccccccccc@{}}
\toprule
\textbf{Method} & \textbf{Warm E2E} & \textbf{Setup (W/C)} & \textbf{n} & \textbf{Return $\uparrow$} & \textbf{Fails $\downarrow$} & \textbf{Strict SR $\uparrow$} & \textbf{Local MPJPE $\downarrow$} & \textbf{Global MPJPE $\downarrow$} & \textbf{SC Rate $\downarrow$} \\
\midrule
\rowcolor{rowsub}MimicDuo (85 s) & 1:25 & 5s / 14s & 3 & 0.9664 & 0.0 & 99.998\% & 17.97 & 67.53 & 0.41\% \\
\rowcolor{rowours}MimicDuo & 15:19 & 5s / 14s & 3 & 0.9729 & 0.0 & 100.000\% & 16.00 & 49.39 & 0.36\% \\
XMimic-v6 & 1:26 & 15s / --- & 3 & 0.9657 & 1.7 & 99.998\% & 17.79 & 71.22 & 0.46\% \\
MimicNow & 15:57 & 81s / 540s & 3 & 0.9523 & 0.3 & 99.977\% & 23.98 & 84.81 & 0.54\% \\
MimicNow (Official) & 14:52 & 60s / 540s & 3 & 0.9537 & 0.0 & 99.982\% & 23.67 & 82.67 & 0.52\% \\
XMimic-v4 & $\approx$ 16:10 & 70s / 454s & 2 & 0.9679 & 5.5 & 99.993\% & 15.39 & 69.85 & 17.40\% \\
BlinkMimic 2 & $\approx$ 13:53 & 40s / 45s & 3 & 0.9419 & 15.0 & 99.952\% & 21.60 & 101.99 & 19.43\% \\
InstantTrack & $\approx$ 15:40 & 40s / 45s & 3 & 0.9209 & 66.3 & 99.847\% & 24.97 & 107.75 & 20.60\% \\
$\nabla$PO \textdagger{} \textdagger{} & $\approx$ 15:33 & 33s / 38s & 3 & 0.9467 & 30.3 & 99.941\% & 20.00 & 91.41 & 14.44\% \\
$\nabla$Mimic $\times$ MotrixGrad & $\approx$ 15:25 & 25s / 25s & 2 & 0.9304 & 859.0 & 99.055\% & 19.41 & 117.88 & 17.79\% \\
$\nabla$Mimic v0.2 \textdagger{} \textdagger{} & $\approx$ 16:00 & 60s / 60s & 3 & 0.8856 & 1739.7 & 97.779\% & 29.64 & 221.25 & 16.46\% \\
SuperMimic & $\approx$ 15:24 & 24s / 24s & 3 & 0.9077 & 681.0 & 96.799\% & 27.08 & 217.04 & 19.68\% \\
\bottomrule
\end{tabular}
\end{adjustbox}
\end{table}

Fig. 6 places all single-RTX-5090 checkpoints on the plane of delivery time versus tracking quality, with error bars showing the sample standard deviation across seeds. For return and failure count, the 85 s and 15.3 min checkpoints of MimicDuo form the frontier; for local MPJPE, the frontier consists of these two points together with XMimic-v6. The cross-seed standard deviation of the MimicDuo return is on the order of $10^{-4}$, which indicates that the results are insensitive to the random seed.

\begin{figure}[!htbp]
\centering
\includegraphics[width=\linewidth]{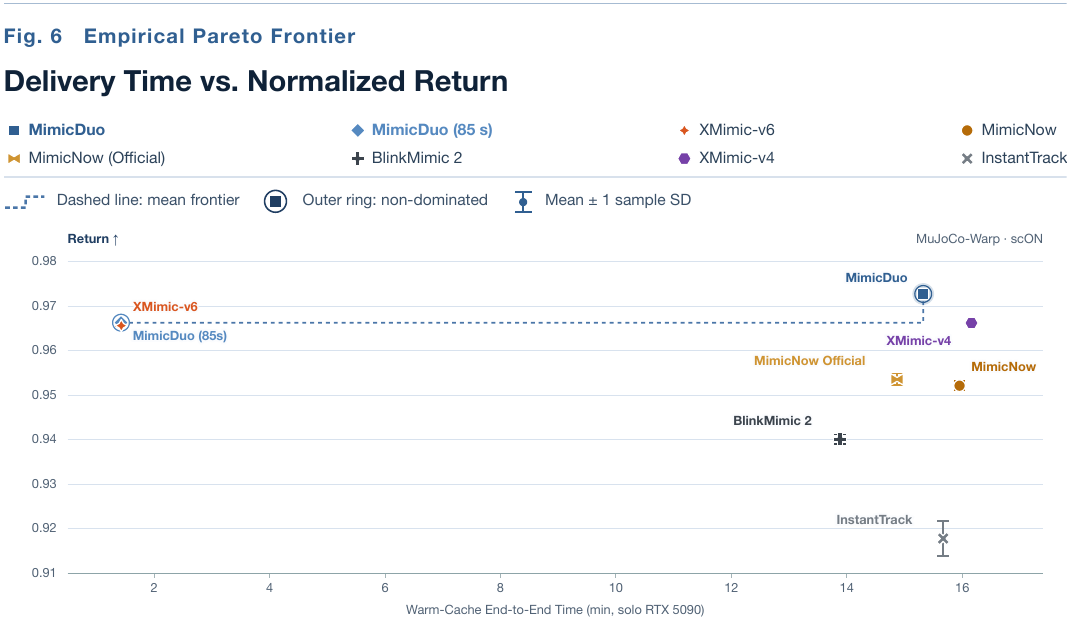}
\renewcommand{\thefigure}{6}\renewcommand{\theHfigure}{F6}
\caption{\textbf{Empirical Pareto frontier of delivery time versus tracking quality on a single RTX 5090.} The horizontal axis is end-to-end delivery time; error bars show the sample standard deviation (denominator $n-1$; the lower bound for failures is clipped at 0). The dashed line marks the non-dominated points in terms of means; per-seed values can be inspected in the table below.}\label{fig:6}
\end{figure}

\begin{figure}[!htbp]
\centering
\includegraphics[width=\linewidth]{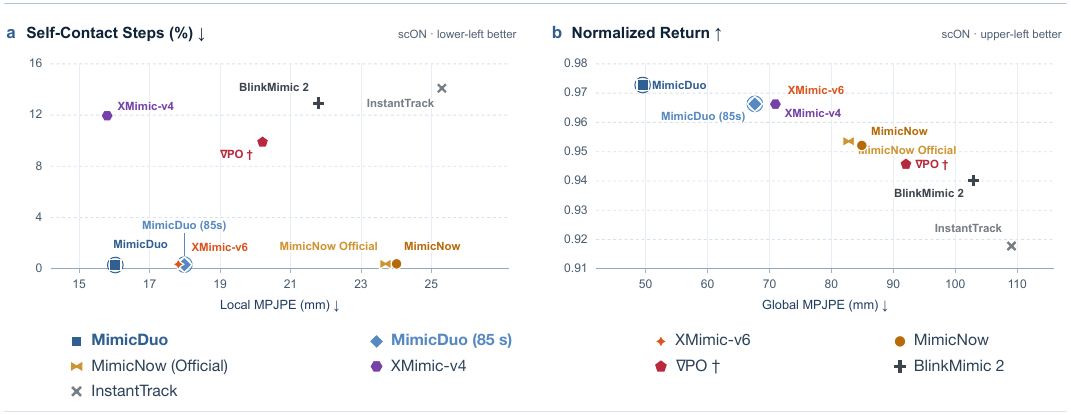}
\renewcommand{\thefigure}{7}\renewcommand{\theHfigure}{F7}
\caption{\textbf{Pose accuracy, self-contact, and global trajectory accuracy under scON (129,514 motions).} Left: local MPJPE versus the fraction of steps in self-contact (lower left is better). Right: global MPJPE versus normalized return (upper left is better). All methods use the same weights as in Table 2; \textdagger{} denotes RTX 6000D.}\label{fig:7}
\end{figure}

Fig. 7 views three kinds of metrics together. In the left panel there is a trade-off between local accuracy and self-contact rate: XMimic-v4, trained without a self-collision constraint, has slightly lower local error than ours and a self-contact rate above 10\%; MimicDuo sits in the lower-left corner and meets both requirements, with a local error of \textbf{16.0 mm} and a self-contact rate of \textbf{0.29\%}. In the right panel, once root translation and yaw are included, the gaps between methods widen: the global MPJPE of MimicDuo is \textbf{49.5 mm}, and its 85 s checkpoint (67.6 mm) is also below all baselines. Global error measures exactly the slowly accumulating root drift, the kind of deviation that two-horizon training targets.

\subsection{Ablation of Design Elements and the Lower Bound of the Short Horizon}

Fig. 8a summarizes controlled comparisons of the design elements, with numerical details in \hyperref[sec:systemdata]{Table B2}; for the starred items, the number of training steps or the screening time changes along with the configuration, so they are configuration comparisons and not single-factor attributions. Fig. 8b examines the lower bound of the short-horizon window length.

\begin{figure}[!htbp]
\centering
\includegraphics[width=\linewidth]{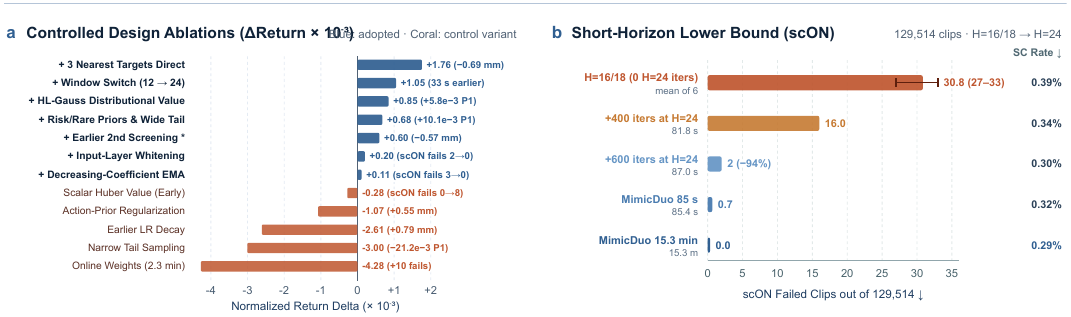}
\renewcommand{\thefigure}{8}\renewcommand{\theHfigure}{F8}
\caption{\textbf{Ablation of design elements and the lower bound of the short-horizon window length (129,514 motions).} (a) Change in normalized return ($\times 10^{-3}$) of each design element relative to its control: blue bars are gains from adding the element, coral bars are changes when it is replaced by a control variant; starred items are configuration comparisons (see Table B2), and parentheses give the change in local MPJPE, 1st-percentile return (P1), or failure count. (b) Full-library scON failure count and self-contact rate when the window stays at $H=16/18$ steps (0.32--0.36 s; mean and range of 6 configurations) and after switching to $H=24$ steps (0.48 s) for a further 400 and 600 iterations, compared with the 85 s and 15.3 min checkpoints of MimicDuo. The first three groups are single-seed runs with 8 GPUs running concurrently on one machine, and the times beside their bars are measured under that condition; the last two are three-seed means on a dedicated single GPU, so the two kinds of times are not directly comparable.}\label{fig:8}
\end{figure}

\textbf{Observation and value estimation.} Feeding the 3 nearest reference targets directly into the input layer gives the largest gain: return rises by 1.76$\times$10\textsuperscript{$-$}\textsuperscript{3} and local MPJPE falls by 0.69 mm, indicating that the bottleneck encoding loses high-frequency information in the near targets. The distributional value raises the 1st-percentile return (P1) by 5.8$\times$10\textsuperscript{$-$}\textsuperscript{3} in the steady phase; when it is replaced by scalar regression early in training, the full-library scON failure count goes from 0 to 8, consistent with the heavy-tail analysis of Section 4.3.

\textbf{Sampling width and weight averaging.} Long-tail sampling needs sufficient width: risk and rare-pose priors with a wider tail-sampling range raise P1 by 10.1$\times$10\textsuperscript{$-$}\textsuperscript{3}, whereas narrowing the range to a few of the hardest clips lowers P1 by 21.2$\times$10\textsuperscript{$-$}\textsuperscript{3}, as the remaining long-tail clips degrade for lack of training. Weight averaging matters as well: delivering the online weights directly lowers return by 4.3$\times$10\textsuperscript{$-$}\textsuperscript{3}, while an EMA with a decreasing coefficient keeps deliverable quality both early and late. Switching from a shorter to a longer window brings early convergence forward by about 33 s without loss of final accuracy.

\begin{casebox}{Case Study --- Lower Bound of the Short-Horizon Window}
\textbf{How Short Can the Short Horizon Be?}\par\smallskip
Since the short horizon is responsible for correction alone, a natural question is whether the window can be shorter in exchange for more iterations. We train 6 configurations with windows of 0.32 s or 0.36 s. Their mean return at about 84 s is on par with or above XMimic-v6, but in full-library scON evaluation the failure count of all 6 stays at \textbf{27--33}; changing the learning rate, the start of screening, or the number of value updates does not lower it.

After the window is switched to 0.48 s and training continues, the failure count drops: 16 after 400 iterations and \textbf{2} after 600, and the self-contact rate falls with it. Mean return hardly changes in the process; the change is concentrated in the tail. This comparison indicates that the short horizon has a lower bound: drift on the scale of seconds can be left to the state to carry, but the window itself has to cover the mechanical response of one foot exchange and landing unload; otherwise the gradients related to leg collision avoidance and landing recovery are truncated before the contact process completes. Our 0.48 s window is chosen accordingly.

\end{casebox}

\subsection{Long Tail, Perturbations, Unseen Motions, and Cross-Simulator Agreement}

Mean return is determined mostly by the ordinary motions that make up the majority. Fig. 9 and Table 5 test the policies beyond the mean in four respects: quantiles of the full-library return, a hard subset, external pushes and an unseen motion library, and agreement between two simulators.

\begin{figure}[!htbp]
\centering
\includegraphics[width=\linewidth]{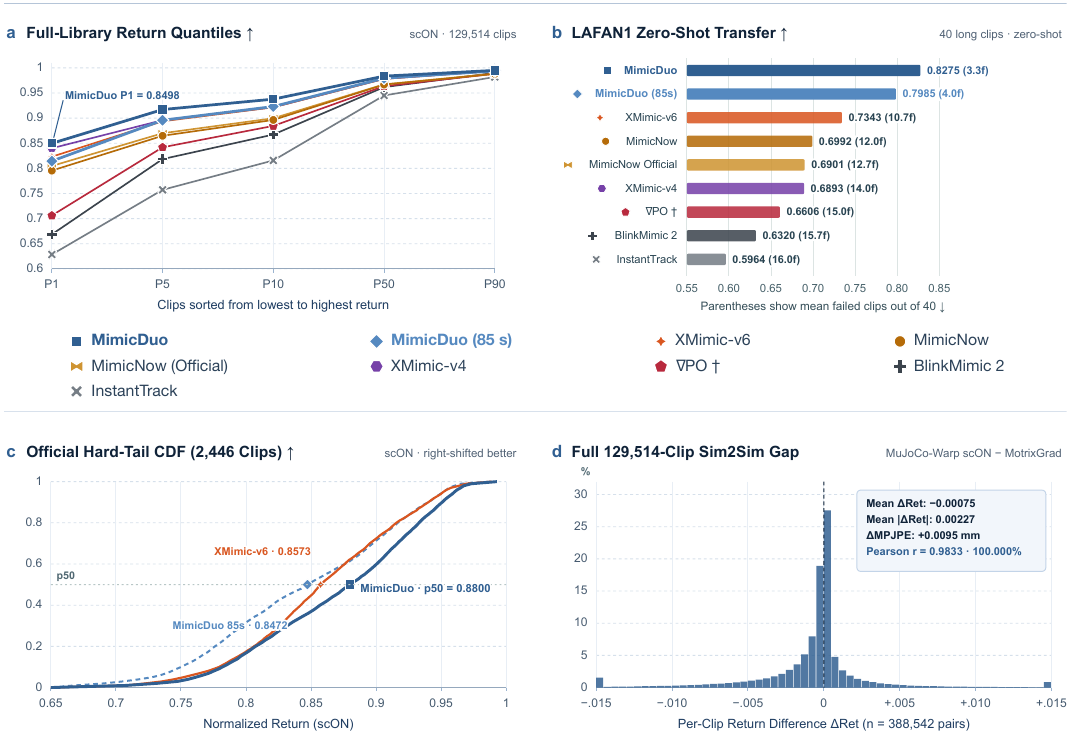}
\renewcommand{\thefigure}{9}\renewcommand{\theHfigure}{F9}
\caption{\textbf{Return quantiles, transfer to an unseen library, the hard subset, and cross-simulator agreement.} (a) scON return quantiles over 129,514 motions; (b) zero-shot return and mean failure count on LAFAN1 (40 long motions); (c) cumulative distribution of return on the 2,446-clip hard subset (Hard-Tail, scON); (d) distribution of the per-clip return difference between MuJoCo-Warp scON and MotrixGrad over all 129,514 motions $\times$ 3 seeds. \textdagger{} denotes RTX 6000D.}\label{fig:9}
\end{figure}

\textbf{Quantiles and the hard subset.} In the distribution of full-library scON return, MimicDuo is above the other 8 configurations at every quantile from the 1st to the 90th percentile (Fig. 9a); its 1st-percentile return is \textbf{0.850}, against 0.823 for XMimic-v6. On the 2,446-clip hard subset (Hard-Tail) selected from the same library, the return distribution of MimicDuo shifts to the right as a whole, with a mean of \textbf{0.871} and zero failures on all three seeds; the 85 s checkpoint also has zero failures on this subset.

\begin{table}[!htbp]
\centering\footnotesize
\renewcommand{\thetable}{5}\renewcommand{\theHtable}{T5}
\caption{\textbf{Transfer to an unseen library (LAFAN1), strong pushes (2,048 clips), and the hard subset (Hard-Tail, 2,446 clips, scON).} All methods use the same weights as in Table 2, with $n=3$ by default; superscripts mark other sample sizes, a dash means not measured, and \textdagger{} denotes RTX 6000D.}\label{tab:5}
\vspace{2pt}
\begin{adjustbox}{max width=\linewidth}
\begin{tabular}{@{}lccccc@{}}
\toprule
\textbf{Method} & \textbf{LAFAN1 (40) Ret / Fails} & \textbf{Strong Push (2,048) Fails / Ret} & \textbf{Hard-Tail (2,446) Ret / Fails} & \textbf{Hard-Tail MPJPE $\downarrow$} & \textbf{Hard-Tail P50 / P1 $\uparrow$} \\
\midrule
\rowcolor{rowsub}MimicDuo (85 s) & 0.7985 / 4.0 & 1.0 / 0.9012 & 0.8445 / 0.0 & 62.48 mm & 0.8472 / 0.6678 \\
\rowcolor{rowours}MimicDuo & 0.8275 / 3.3 & 0.3 / 0.9108 & 0.8708 / 0.0 & 58.58 mm & 0.8800 / 0.7073 \\
XMimic-v6 & 0.7343 / 10.7 & 2.7 / 0.9117 & 0.8576 / 1.3 & 59.16 mm & 0.8573 / 0.7076 \\
MimicNow & 0.6992 / 12.0 & --- & --- & --- & --- \\
MimicNow (Official) & 0.6901 / 12.7 & --- & --- & --- & --- \\
XMimic-v4 & 0.6893 / 14.0\textsuperscript{ 2} & --- & --- & --- & --- \\
BlinkMimic 2 & 0.6320 / 15.7 & --- & --- & --- & --- \\
InstantTrack & 0.5964 / 16.0 & --- & --- & --- & --- \\
$\nabla$PO \textdagger{} \textdagger{} & 0.6606 / 15.0 & --- & --- & --- & --- \\
\bottomrule
\end{tabular}
\end{adjustbox}
\end{table}

\textbf{Unseen library and external pushes.} The 40 long LAFAN1 motions are not in the training set. The zero-shot return of MimicDuo on them is \textbf{0.83}, against 0.73 for XMimic-v6, the highest baseline; the checkpoint trained for 85 s is already above every baseline with a 15-minute budget. In the strong-push test MimicDuo averages 0.3 failures, against 2.7 for XMimic-v6. We attribute both results to a common source: the policy's gradients come from actual rigid-body dynamics, and its training start states are the off-reference states it reaches itself, so what it learns is recovery from deviation, beyond memorizing the training trajectories.

\textbf{Cross-simulator agreement.} The training engine and the evaluation simulator implement dynamics differently, so we verify that policy performance does not depend on one particular simulator. Over all 129,514 clips and 3 seeds, \textbf{388,542} rollouts in total, we pair MotrixGrad and MuJoCo-Warp scON clip by clip: mean return differs by less than 0.001, the Pearson correlation of per-clip return is \textbf{0.983}, and the pass/fail decisions agree on every rollout. At the level of closed-loop policies, the discrete impulse dynamics of MotrixGrad and MuJoCo-Warp thus lead to the same conclusions.

\section{Real-Robot Validation}\label{sec:hardware}

We demonstrate a policy trained with our framework on a real Unitree G1. Fig. 10 records a standing backflip: the robot crouches to load, swings its arms and takes off, rotates in the air, lands with bent knees to absorb the impact, and returns to standing. A backflip combines a flight phase, a full rotation, and a landing impact, and is among the most dynamic motions in the library; this continuous footage shows that a policy trained in simulation with physics gradients, and running on deployable observations, can complete such a motion on the real robot.

\begin{figure}[!htbp]
\centering
\includegraphics[width=\linewidth]{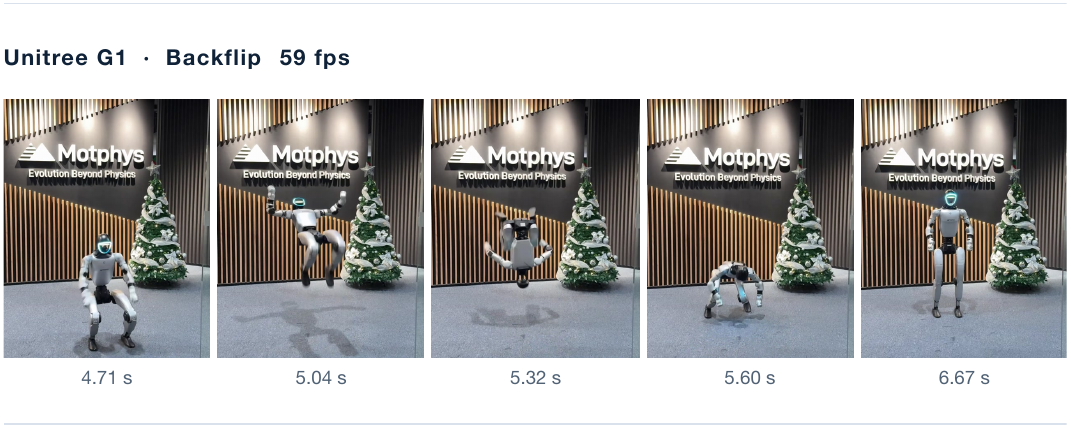}
\renewcommand{\thefigure}{10}\renewcommand{\theHfigure}{F10}
\caption{Continuous real-robot Unitree G1 backflip footage. Five key phases are sampled along the original timeline.}\label{fig:10}
\end{figure}

\section{Limitations}\label{sec:limitations}

The conclusions of this paper have boundaries in three respects. \textbf{Contact modeling.} Self-collision during training is approximated by a capsule-clearance cost instead of solved contact impulses, and the in-training termination criterion uses pelvis height and the vertical direction alone, which is insensitive to 3D orientation deviation in full-rotation motions; such deviation is measured by the strict criterion in evaluation. \textbf{Scope of the engine.} The throughput of MotrixGrad comes from specialization to the fixed rigid-body topology of the G1; for robots of other morphologies the solver kernels must be regenerated and their gradients verified. \textbf{Deployment setting.} The policy relies on a root-orientation observation that includes yaw and on a 0.88 s reference look-ahead, and the real-robot part is a qualitative demonstration; real-time teleoperation without external localization and quantitative real-robot evaluation over repeated trials are outside the scope of this paper.

\section{Conclusion}\label{sec:conclusion}

Training a general humanoid tracking policy on a library of 100,000 motions is difficult because of a mismatch between two time scales: finding instability requires full long trajectories, while gradients can be computed over short windows alone. MimicDuo shows that resolving this mismatch does not require a world model: let the states the policy actually reaches, not the gradients, cross the long horizon; find instabilities by long-horizon forward screening and correct them with short-horizon analytic gradients, both within one physics simulation. The decomposition is feasible because the algorithm and the engine are designed together: MotrixGrad serves just these two workloads, and so provides, on a single consumer GPU, both the throughput that full-library screening needs and the memory efficiency that short-window backpropagation needs.

On a single RTX 5090, at about 85 seconds a single training run already leads the fastest world-model baseline in return, failures, global trajectory error, and self-contact rate in full-library evaluation with self-collision forces; at 15.3 minutes all three seeds have zero failures over the library, global trajectory error is about 30\% below that baseline, and perturbation recovery and performance on an unseen library are the best among all methods. The experiments also yield two more general observations: the short horizon has a lower bound of about 0.48 s, corresponding to the mechanical response of one foot exchange and landing; and evaluation with body self-collision forces distinguishes policies whose nominal errors are close, which makes it suitable as a routine measure for general tracking.

\FloatBarrier
\appendix
\renewcommand{\thesection}{\Alph{section}}

\section{Reproducibility and Evaluation Details}\label{sec:appendix}

\subsection*{Training Configuration and Key Hyperparameters}

MimicDuo uses one training configuration throughout the paper. \textbf{Policy.} The input has 1,704 dimensions: a 10-frame proprioceptive history (93 per frame: 29 joint angles relative to the default pose, 29 joint velocities, 3 base angular velocity, 3 projected gravity, and 29 previous action), a 6-dimensional pelvis orientation error, a 224-dimensional local rigid-body kinematics observation (positions and 6D rotations of 14 tracked bodies in the pelvis frame and their deviations from the reference), and 8 future reference frames (control-step offsets 0, 1, 2, 3, 8, 16, 28, 44; 68 per frame, 544 in total). The future reference is compressed by a 2-layer encoder (widths 512, 256) into a 64-dimensional feature, and the 3 nearest frames (204 dimensions) are also fed directly into the policy input layer. The trunk is a 4-layer equivariant MLP (widths 2,048, 1,024, 512, 256; RMSNorm; linear action head). \textbf{Value network.} The input is a 922-dimensional privileged state (proprioception, a 9-dimensional anchor-relative state, a 4-dimensional root error, 239-dimensional multi-body tracking errors, the 544-dimensional future reference, and 33 dynamics-randomization parameters). Each of the two networks has 2 residual blocks of width 384 and outputs an HL-Gauss distribution over 32 bins on $[-5,5]$ (the Gaussian soft label has a standard deviation of 0.75 bin widths), with a zero-initialized output head. \textbf{Optimization.} There are 2,048 parallel environments, the discount factor is $\gamma=0.98$, and value targets are TD($\lambda$) with $\lambda$ = 0.95, built from the tracking reward, with the bootstrap value taken as the smaller of the two target networks and clipped to $[-5,5]$; the target networks use a soft-update coefficient of 0.05, and value updates draw on data from the 2 most recent iterations. The window is 12 steps at first (0.24 s, 2 value updates per iteration) and 24 steps from iteration 2,300 (0.48 s, 3 value updates); the value minibatch is 4,096. Policy and value networks both use NorMuon (3 Newton--Schulz orthogonalization steps), and the policy input layer adds a block-wise whitening preconditioner refreshed every 10 steps. Training uses bfloat16 mixed precision; 8-bit floating point is used solely for gradient-free target-value forward passes at intermediate steps. Policy and value observations are normalized with running statistics.

\textbf{Randomization and constraints.} Ground friction is drawn from $\mathcal U[0.3,1.2]$, joint zero offsets are $\pm0.01\,\mathrm{rad}$, and the center-of-mass offset is $\pm[0.025,0.05,0.05]\,\mathrm m$. Proprioceptive noise half-widths are $0.01\,\mathrm{rad}$ for joint angles, $0.5\,\mathrm{rad/s}$ for joint velocities, $0.2\,\mathrm{rad/s}$ for base angular velocity, and $0.05$ for projected gravity. Soft joint limits are 0.90 of the hard limits, and the action-rate penalty weight is $-$0.10. The capsule-clearance cost uses a $36\,\mathrm{mm}$ margin for the legs (weight 0.78); the other candidate pairs target the reference clearance, clipped to $1.5\text{–}8\,\mathrm{mm}$ (weight 0.102). The boundary cost has weight $\beta=0.75$ and thresholds $d_z^{\max}=0.25\,\mathrm m$ and $d_g^{\max}=0.8$, smoothing temperatures $\kappa_z=0.015\,\mathrm m$ and $\kappa_g=0.03$, and is enabled from iteration 2,000. The capsule-clearance and boundary costs enter the policy objective alone. Reset push perturbations start at iteration 2,000 and their magnitude factor increases linearly from 0.25 to 1.0 over 2,500 iterations; none is applied at the first frame of a clip. \textbf{Screening and curriculum.} Screening starts at iteration 2,000; the first pass covers 25\% of the library, four passes cover all of it, and every pass rechecks known failing clips and clips close to the termination boundary. After iteration 3,000 the screening interval is 1,500 iterations. Continuing state streams are enabled from iteration 1,800, with 2,048 streams; after a 150-step burn-in they advance 2 control steps per iteration, and 25\% of reset start states are drawn from them. In prior sampling, the shares of risky moments and rare poses decrease from 30\% and 15\% to 20\% and 10\%. When fewer than 200 clips fail, branch sampling is balanced over the 2,048 hardest clips. Table A1 summarizes the schedules.

\begin{table}[!htbp]
\centering\footnotesize
\renewcommand{\thetable}{A1}\renewcommand{\theHtable}{TA1}
\caption{\textbf{Schedule parameters of MimicDuo.} The window switch, the policy learning rate, the EMA coefficient, screening, and prior shares are set by iteration count. \textdaggerdbl{} The nodes of the value learning rate are counted in cumulative value updates, with the middle node at update 11,400 and the end node at update 105,000; there are 2 updates per iteration for the first 2,300 iterations and 3 thereafter, so the middle node falls at about iteration 4,570, and 102,700 updates have accumulated by the end of training.}\label{tab:A1}
\vspace{2pt}
\begin{adjustbox}{max width=\linewidth}
\begin{tabular}{@{}l>{\raggedright\arraybackslash}p{0.22\linewidth}c>{\raggedright\arraybackslash}p{0.22\linewidth}cc@{}}
\toprule
\textbf{Window Switch} & \textbf{Policy LR (Init / Mid / End)} & \shortstack[c]{\textbf{Value LR \textdaggerdbl{} (Init /}\\\textbf{Mid / End)}} & \textbf{EMA Coefficient (Init / Mid / End)} & \textbf{Screening (Start / S1 / S2)} & \shortstack[c]{\textbf{Priors (Risky /}\\\textbf{Rare)}} \\
\midrule
\rowcolor{rowours}12 $\rightarrow$ 24 steps @ 2.3k & 1.25e$-$3 $\rightarrow$ 2.1e$-$4 (@3.8k) $\rightarrow$ 2e$-$5 (@35k) & 1.3e$-$3 $\rightarrow$ 3.8e$-$4 $\rightarrow$ 3e$-$5 & 0.18 $\rightarrow$ 0.007 (@3.2k) $\rightarrow$ 0.004 (@13k) & 2k(25\%) / 1.8k / 1.5k it & 30$\rightarrow$20\% / 15$\rightarrow$10\% \\
\bottomrule
\end{tabular}
\end{adjustbox}
\end{table}

\subsection*{Evaluation Settings, Dataset Alignment, and Cross-Simulator Audit}\label{sec:baselines}

\begin{figure}[!htbp]
\centering
\includegraphics[width=\linewidth]{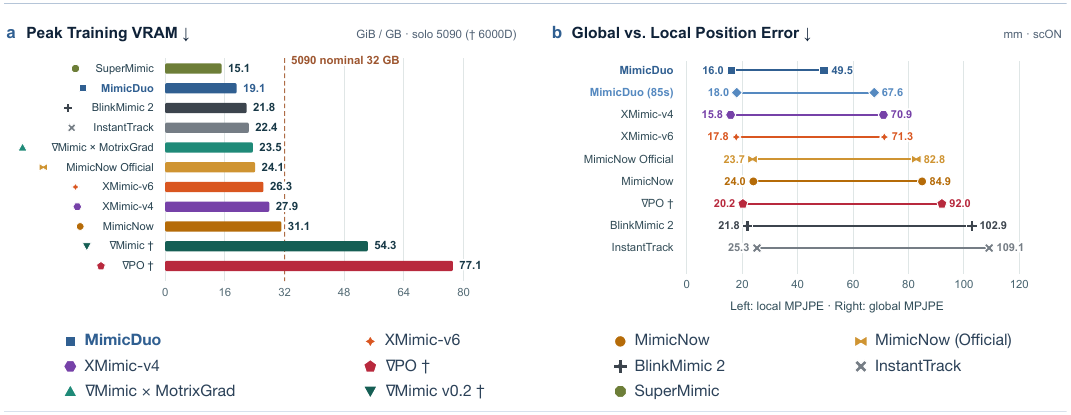}
\renewcommand{\thefigure}{A1}\renewcommand{\theHfigure}{FA1}
\caption{\textbf{Peak training memory and scON position error (129,514 motions).} Left: peak memory of each method over the complete training process; for MimicNow both the local reproduction and the officially reported value are shown. Right: local versus global MPJPE under scON. \textdagger{} denotes RTX 6000D.}\label{fig:A1}
\end{figure}

With memory sampled every 200 ms over the whole process, the peak of a complete MimicDuo training run (including the buffers of full-library screening) is \textbf{19.14 GiB}, against 26.33 GiB for XMimic-v6 and 31.14 GiB for the local reproduction of MimicNow.

\textbf{Timing.} All times in the main text are end-to-end, from process start to the completed write of the corresponding checkpoint, measured with a warmed compilation cache. MimicDuo takes 4.67 $\pm$ 0.09 s from start to the end of graph capture, and the standard deviation of time over three seeds is 0.34 s at the 85.4 s checkpoint and 1.65 s at 15.3 min (all cross-seed dispersions in this paper are sample standard deviations). XMimic-v6 takes about 15 s to start, delivers its weights at 85.72 $\pm$ 0.36 s, and exits at 86.72 s. It saves 23 checkpoints during training, while MimicDuo saves 2 up to the 85 s checkpoint; a rerun of MimicDuo with 6 more saves takes 86.0 s, so the main text treats the two as equal in time. \textbf{Trajectory splicing.} In Figs. 1 and 4, checkpoints at 72.9 s and earlier come from a separate set of three-seed runs stopped early, and later checkpoints from the full runs; their agreement at the 85 s checkpoint was verified on one seed (return difference $-$0.00006, identical failure count, local MPJPE difference $-$0.055 mm). \textbf{Screening versus evaluation.} In-training screening uses the deterministic action of the current online policy, whereas the evaluations in Tables 2--5 use EMA weights; the two are counted separately. Screening shards in the main experiments are assigned by clip index, so a pair of mirrored clips may fall into different shards; the released code also supports grouping by motion name.

\textbf{Dataset alignment.} The main experiments use the 129,514-clip BONES-SEED catalog. The 60-minute baselines in Fig. 5 keep the 129,487-clip catalog of their long-schedule evaluation, whose intersection with the former has 129,420 clips; checked method by method, the mean return on the intersection differs from the result on each catalog by less than 0.0001. The 2,446-clip hard subset of Table 5 and Fig. 9c is taken from the 129,514-clip catalog.

\textbf{Cross-simulator audit of MimicNow.} In its native Newton evaluation, the MimicNow paper applies an initial-pose correction to clips with insufficient initial leg clearance~\cite{r4}; our evaluation starts every method from frame 0 of the raw reference in MuJoCo-Warp (scOFF and scON) and in MotrixGrad. Table A2 shows that, for both the officially released weights and the locally reproduced ones, the three simulators give closely matching returns and failure counts, which indicates that the common evaluation pipeline introduces no systematic bias against this baseline.

\begin{table}[!htbp]
\centering\footnotesize
\renewcommand{\thetable}{A2}\renewcommand{\theHtable}{TA2}
\caption{\textbf{Cross-audit of MimicNow in three simulators (129,514 motions, three seeds).} The native Newton column follows its official evaluation pipeline (with the initial-pose correction); MuJoCo-Warp and MotrixGrad start from raw frame 0.}\label{tab:A2}
\vspace{2pt}
\begin{adjustbox}{max width=\linewidth}
\begin{tabular}{@{}lcccccc@{}}
\toprule
\textbf{MimicNow Checkpoint} & \textbf{Budget / Iters} & \textbf{Native Newton Ret $\uparrow$} & \textbf{Native Fails $\downarrow$} & \shortstack[c]{\textbf{MJW scOFF Ret /}\\\textbf{Fails}} & \shortstack[c]{\textbf{MJW scON Ret /}\\\textbf{Fails}} & \shortstack[c]{\textbf{MotrixGrad Ret /}\\\textbf{Fails}} \\
\midrule
Official Release & 892.2 s / 5,027 & 0.9536 & 0.3 (0 / 0 / 1) & 0.9537 / 0.0 & 0.9536 / 0.0 & 0.9533 / 0.0 \\
Local Repro (892 s Checkpoint) & 892.0 s / 4,162 & 0.9510 & 2.0 (2 / 2 / 2) & 0.9512 / 0.3 & 0.9510 / 1.3 & 0.9508 / 1.7 \\
Local Repro (Final) & 15.3 m pure / 4,416 & 0.9522 & 1.0 (0 / 3 / 0) & 0.9523 / 0.3 & 0.9521 / 1.3 & 0.9518 / 0.7 \\
\bottomrule
\end{tabular}
\end{adjustbox}
\end{table}

\textbf{Paradigms and versions of the baselines.} $\nabla$PO~\cite{r6} backpropagates policy gradients through the differentiable physics of NablaEngine; its official BONES-SEED configuration also includes an auxiliary world model for pre-screening, and its peak training memory exceeds 32 GB, so it runs on an RTX 6000D. MimicNow, XMimic v4/v6, BlinkMimic 2, and InstantTrack backpropagate policy gradients through a learned world model. Our description of $\nabla$Mimic follows version 2 of its paper~\cite{r5}, and the experiments use the v0.2 release; one seed of the ported configuration diverged at about 19 minutes of training, and curves and tables report the two seeds that completed. Table A3 lists the full-library results of both configurations at 60 minutes.

\begin{table}[!htbp]
\centering\footnotesize
\renewcommand{\thetable}{A3}\renewcommand{\theHtable}{TA3}
\caption{\textbf{Full-library results of $\nabla$Mimic v0.2 after 60 minutes of training.} Both configurations are evaluated in MuJoCo-Warp under scOFF and scON; time excludes initialization.}\label{tab:A3}
\vspace{2pt}
\begin{adjustbox}{max width=\linewidth}
\begin{tabular}{@{}lccccccc@{}}
\toprule
\textbf{Method \& Engine} & \textbf{GPU} & \textbf{n} & \textbf{Mode} & \textbf{Return $\uparrow$} & \textbf{Fails $\downarrow$} & \textbf{Local MPJPE $\downarrow$} & \textbf{SC Rate $\downarrow$} \\
\midrule
$\nabla$Mimic v0.2 (NablaEngine) & RTX 6000D & 3 & scOFF & 0.9129 & 1451.0 & 23.52 & 17.840\% \\
$\nabla$Mimic v0.2 (NablaEngine) & RTX 6000D & 3 & scON & 0.9111 & 1791.3 & 23.75 & 12.400\% \\
$\nabla$Mimic $\times$ MotrixGrad & RTX 5090 & 2 & scOFF & 0.9462 & 515.5 & 16.11 & 18.300\% \\
$\nabla$Mimic $\times$ MotrixGrad & RTX 5090 & 2 & scON & 0.9426 & 1066.0 & 16.61 & 12.222\% \\
\bottomrule
\end{tabular}
\end{adjustbox}
\end{table}

\textbf{Definition of the empirical Pareto frontier.} Over all single-RTX-5090 checkpoints in Table A4, Fig. 6 computes the two-dimensional non-dominated set of sample means for end-to-end time and the selected quality metric (return, local MPJPE, or failure count): a point is on the frontier if no other point has no longer time, no worse quality, and a strict improvement in at least one of the two. The zoomed view keeps all frontier points and neighboring points with return $\ge 0.945$, failures $\le 12$, or local error $\le 24\,\mathrm{mm}$.

\begin{table}[!htbp]
\centering\footnotesize
\renewcommand{\thetable}{A4}\renewcommand{\theHtable}{TA4}
\caption{\textbf{Per-seed failure counts and dispersion of the main-table checkpoints (129,514 motions).} Failure counts are listed in seed order; the dispersion of return is the sample standard deviation $s$ (denominator $n-1$). \textdagger{} denotes RTX 6000D, $\approx$ marks end-to-end times converted from measured startup cost, and a dash means not measured.}\label{tab:A4}
\vspace{2pt}
\begin{adjustbox}{max width=\linewidth}
\begin{tabular}{@{}lcccccccc@{}}
\toprule
\textbf{Method} & \textbf{Warm E2E} & \textbf{Checkpoint} & \textbf{Seeds} & \textbf{scON Fails $\downarrow$} & \textbf{scOFF Fails $\downarrow$} & \textbf{scON SD} & \textbf{scOFF SD} & \textbf{Peak VRAM $\downarrow$} \\
\midrule
\rowcolor{rowsub}MimicDuo (85 s) & 1:25 & \texttt{it=4,000} & s0 s1 s2 & 1 / 0 / 1 & 0 / 0 / 0 & 0.00017 & 0.00018 & 19.14 \\
\rowcolor{rowours}MimicDuo & 15:19 & \texttt{it=35,000} & s0 s1 s2 & 0 / 0 / 0 & 0 / 0 / 0 & 0.00011 & 0.00011 & 19.14 \\
XMimic-v6 & 1:26 & \texttt{it=1,150} & s0 s1 s2 & 0 / 4 / 1 & 0 / 4 / 1 & 0.00006 & 0.00007 & 26.33 \\
MimicNow & 15:57 & \texttt{final.pt} & s0 s1 s2 & 0 / 1 / 3 & 0 / 0 / 1 & 0.00102 & 0.00102 & 31.14 \\
MimicNow (Official) & 14:52 & \texttt{mimicnow\_seed\{0,1,2\}.pt} & s0 s1 s2 & 0 / 0 / 0 & 0 / 0 / 0 & 0.00130 & 0.00131 & 24.10 \\
XMimic-v4 & $\approx$ 16:10 & \texttt{ckpt\_t15m} & s1 s2 & 41 / 58 & 2 / 9 & 0.00041 & 0.00039 & 27.90 \\
BlinkMimic 2 & $\approx$ 13:53 & \texttt{ckpt\_006500.pt} & s0 s1 s2 & 64 / 131 / 147 & 15 / 14 / 16 & 0.00107 & 0.00095 & 21.80 \\
InstantTrack & $\approx$ 15:40 & \texttt{ckpt\_t15m} & s0 s1 s2 & 329 / 332 / 287 & 72 / 61 / 66 & 0.00386 & 0.00385 & 22.40 \\
$\nabla$PO \textdagger{} \textdagger{} & $\approx$ 15:33 & \texttt{wall\_015m} & s0 s1 s2 & 61 / 53 / 66 & 34 / 33 / 24 & 0.00084 & 0.00079 & 77.10 \\
$\nabla$Mimic $\times$ MotrixGrad & $\approx$ 15:25 & \texttt{t15m} & s1 s2 & --- & 1022 / 696 & --- & 0.00153 & 23.50 \\
$\nabla$Mimic v0.2 \textdagger{} \textdagger{} & $\approx$ 16:00 & \texttt{t15m} & s0 s1 s2 & --- & 1666 / 1881 / 1672 & --- & 0.00447 & 54.30 \\
SuperMimic & $\approx$ 15:24 & \texttt{t15m} & s0 s1 s2 & --- & 448 / 940 / 655 & --- & 0.00449 & 15.10 \\
\bottomrule
\end{tabular}
\end{adjustbox}
\end{table}

\section{System Profiling, Power, and Ablation Details}\label{sec:systemdata}

This appendix reports measurements for the system designs of Section 4.6 (Table B1). All comparisons run on the same idle RTX 5090 (rated power 575 W) in alternating ABBA order, with power and memory sampled every 200 ms. \textbf{Equivalence.} The symmetric-block implementation matches the dense one within numerical tolerance: the maximum weight difference after an optimizer update is $4.44\times10^{-5}$, the cosine similarity of value-network backward gradients is 0.99998, and the symmetric screening path gives clip-by-clip identical fall counts over the library. \textbf{Single iteration.} The optimizer within symmetric blocks and the fused value output head reduce the iteration time of the 24-step window from 28.97 ms to about 26 ms; the 12-step phase with 2 value updates takes 14.50 ms. \textbf{Startup and screening.} Memory-mapped loading and the precomputed curriculum sampling table reduce the time from launch to the first iteration from 9.20 s to 4.75 s; the symmetric screening path reduces one full-library pass from 7.86 s to 6.95 s, and the first pass over a 25\% shard takes 2.22 s. \textbf{Choice of precision.} Using 8-bit floating point in policy inference gives no speedup (26.17 ms versus 26.56 ms), and using it in full-library screening changes the fall decisions of the same weights from 1 clip to 8, which is the basis of the second principle in Section 4.6. \textbf{Power.} Mean power over complete training runs with three seeds is 521.8 W, 90.8\% of rated power, with no thermal throttling; near the end of one seed's run an unrelated process was present on another GPU of the host, and the total time on the training GPU differs from the other seeds by 0.04\%.

\begin{table}[!htbp]
\centering\footnotesize
\renewcommand{\thetable}{B1}\renewcommand{\theHtable}{TB1}
\caption{\textbf{Training power, end-to-end throughput, and per-item comparisons on a single RTX 5090.} Top: records of complete training processes with three seeds. Bottom: alternating ABBA comparisons on the same GPU. Environment steps count differentiable short-window rollouts alone, excluding the forward steps of full-library screening and of the continuing state streams; throughput is environment steps divided by end-to-end time.}\label{tab:B1}
\vspace{2pt}
\begin{adjustbox}{max width=\linewidth}
\begin{tabular}{@{}>{\raggedright\arraybackslash}p{0.30\linewidth}cccccc@{}}
\toprule
\textbf{Benchmark (Solo RTX 5090)} & \textbf{Latency / Speedup} & \shortstack[c]{\textbf{Mean /}\\\textbf{Max Power (W)}} & \shortstack[c]{\textbf{\% of Rated Power /}\\\textbf{\% of Power Cap}} & \textbf{Peak VRAM} & \textbf{Updates / Env Steps} & \shortstack[c]{\textbf{End-to-End Time /}\\\textbf{Throughput}} \\
\midrule
\rowcolor{rowours}MimicDuo Full Run (n = 3) & 14.50 / 26.17 ms & 521.8 / 568.5 & 90.8\% / 97.4\% & 19.14 GiB & 35,000 / 1,663.8M & 919.4 s / 1.81 M/s \\
\rowcolor{rowsub}MimicDuo 85 s Milestone (n = 3) & 14.50 / 26.17 ms & 521.8 / 568.5 & 90.8\% / 97.4\% & 19.14 GiB & 4,000 / 140.1M & 85.4 s / 1.64 M/s \\
XMimic-v6 (n = 3) & --- & 461.0 / 484.5 & 80.2\% / --- & 26.33 GiB & 1,150 / --- & 85.7 s (exit 86.7 s) \\
Memory-Mapped Loading + Curriculum Cache (Startup) & 9.200 $\rightarrow$ 4.749 s (1.94$\times$) & --- & --- & 14.03 GiB & Launch to first iteration & Curr 113$\times$ \\
Symmetric Screening: Full Library / 25\% First Pass & 7.863 $\rightarrow$ 6.954 / 2.221 s & 506.8 $\rightarrow$ 471.6 & 88.1\% $\rightarrow$ 82.0\% & --- & 129k / 32.4k & 1.13$\times$ (eq.) / 3.54$\times$ (25\%) \\
Value Updates in the 12-Step Phase: 3 $\rightarrow$ 2 & 15.00 $\rightarrow$ 14.50 ms (1.03$\times$) & 501.2 $\rightarrow$ 486.0 & 87.2\% $\rightarrow$ 84.5\% & 14.03 GiB & Iterations 60--150 & Microbench $-$15.2 W \\
8-Bit Float in 24-Step Policy Inference (Control) & 26.17 $\rightarrow$ 26.56 ms (+0.39) & 452.1 $\rightarrow$ 440.1 & 78.6\% $\rightarrow$ 76.5\% & 16.14 GiB & Iterations 60--150 & Not adopted \\
\bottomrule
\end{tabular}
\end{adjustbox}
\end{table}

Table B2 lists the comparisons behind Fig. 8, including changes in return, local MPJPE, failure count, and 1st-percentile return (P1). For the starred items, the number of training steps, the time of the first screening pass, or the progress of the value learning rate changes along with the configuration, so they are configuration comparisons.

\begin{table}[!htbp]
\centering\footnotesize
\renewcommand{\thetable}{B2}\renewcommand{\theHtable}{TB2}
\caption{\textbf{Numerical details of the design-element comparisons (129,514 motions, RTX 5090).} Top: items of Fig. 8a. Bottom: the short-horizon lower bound, the number of early value updates, and screening precision. Starred items are configuration comparisons and not single-factor attributions.}\label{tab:B2}
\vspace{2pt}
\begin{adjustbox}{max width=\linewidth}
\begin{tabular}{@{}>{\raggedright\arraybackslash}p{0.30\linewidth}ccccccc@{}}
\toprule
\textbf{Comparison} & \textbf{Type} & \textbf{Suite} & \textbf{Base $\rightarrow$ Var Ret} & \textbf{$\Delta$Ret ($\times$10\textsuperscript{$-$}\textsuperscript{3})} & \textbf{$\Delta$MPJPE (mm)} & \textbf{$\Delta$Fails} & \textbf{Key Secondary} \\
\midrule
\rowcolor{rowours}+ Direct Input of 3 Nearest Targets & Adopted & MotrixGrad & 0.96755 $\rightarrow$ 0.96931 & +1.76 & $-$0.69 & 0 $\rightarrow$ 0 & P1 +7.54$\times$10\textsuperscript{$-$}\textsuperscript{3} \\
\rowcolor{rowours}+ Window Switch (12 $\rightarrow$ 24 Steps) & Adopted & MotrixGrad & 0.97208 $\rightarrow$ 0.97314 & +1.05 & $-$0.25 & 0 $\rightarrow$ 0 & P1 +3.82$\times$10\textsuperscript{$-$}\textsuperscript{3} \\
\rowcolor{rowours}+ HL-Gauss Distributional Value & Adopted & MotrixGrad & 0.97124 $\rightarrow$ 0.97208 & +0.85 & $-$0.19 & 0 $\rightarrow$ 0 & P1 +5.82$\times$10\textsuperscript{$-$}\textsuperscript{3} \\
\rowcolor{rowours}+ Risk/Rare-Pose Priors \& Wide Tail Sampling & Adopted & MotrixGrad & 0.97314 $\rightarrow$ 0.97381 & +0.68 & +0.10 & 0 $\rightarrow$ 0 & P1 +10.09$\times$10\textsuperscript{$-$}\textsuperscript{3} \\
\rowcolor{rowours}+ Earlier Second Screening Pass * & Adopted & MJW scON & 0.96586 $\rightarrow$ 0.96646 & +0.60 & $-$0.57 & 0 $\rightarrow$ 0 & gMPJPE $-$2.35 mm \\
\rowcolor{rowours}+ Input-Layer Whitening Preconditioner & Adopted & MJW scON & 0.97301 $\rightarrow$ 0.97321 & +0.20 & $-$0.27 & 2 $\rightarrow$ 0 & P1 +2.18$\times$10\textsuperscript{$-$}\textsuperscript{3} \\
\rowcolor{rowours}+ Decreasing-Coefficient EMA (vs. Fixed) & Adopted & MJW scON & 0.97310 $\rightarrow$ 0.97321 & +0.11 & $-$0.18 & 3 $\rightarrow$ 0 & P1 +2.55$\times$10\textsuperscript{$-$}\textsuperscript{3} \\
\rowcolor{rowours}+ 2 Early Value Updates (vs. 3) * & Adopted & MJW scON & 0.96565 $\rightarrow$ 0.96571 & +0.06 & +0.06 & 5 $\rightarrow$ 2 & Wall $-$1.51 s \\
Window Kept at 16/18 Steps (Mean of 6) & Control & MJW scON & 0.96636 $\rightarrow$ 0.96627 & $-$0.09 & +0.39 & 2 $\rightarrow$ 30.8 & SC 0.30$\rightarrow$0.39\% \\
Scalar Huber Value (Early Training) & Control & MJW scON & 0.97321 $\rightarrow$ 0.97293 & $-$0.28 & +0.31 & 0 $\rightarrow$ 8 & P1 $-$2.39$\times$10\textsuperscript{$-$}\textsuperscript{3} \\
Action-Prior Regularization Added & Control & MotrixGrad & 0.96863 $\rightarrow$ 0.96755 & $-$1.07 & +0.55 & 0 $\rightarrow$ 0 & P1 $-$5.37$\times$10\textsuperscript{$-$}\textsuperscript{3} \\
Earlier Learning-Rate Decay & Control & MotrixGrad & 0.97124 $\rightarrow$ 0.96863 & $-$2.61 & +0.79 & 0 $\rightarrow$ 0 & P1 $-$19.21$\times$10\textsuperscript{$-$}\textsuperscript{3} \\
Narrow Tail Sampling & Control & MotrixGrad & 0.97424 $\rightarrow$ 0.97124 & $-$3.01 & +0.82 & 0 $\rightarrow$ 0 & P1 $-$21.22$\times$10\textsuperscript{$-$}\textsuperscript{3} \\
Online Weights Delivered (2.3 min) & Control & MotrixGrad & 0.96668 $\rightarrow$ 0.96240 & $-$4.28 & +1.44 & 6 $\rightarrow$ 16 & P1 $-$14.88$\times$10\textsuperscript{$-$}\textsuperscript{3} \\
8-Bit Float in Screening (Same Weights) & Control & MotrixGrad & --- & --- & --- & 1 $\rightarrow$ 8 (FP) & $-$0.40 s noisy \\
\bottomrule
\end{tabular}
\end{adjustbox}
\end{table}

Data archive The experiment records, checkpoints, full-library paired audit, and system telemetry of this paper are archived. The SHA-256 fingerprint of the 129,514-clip BONES-SEED catalog used is \texttt{a507\allowbreak{}daa4\allowbreak{}4611\allowbreak{}020d\allowbreak{}f8e4\allowbreak{}e6e1\allowbreak{}3ffd\allowbreak{}f4c9\allowbreak{}3ca6\allowbreak{}ee41\allowbreak{}ecc7\allowbreak{}14a4\allowbreak{}8d47\allowbreak{}1cda\allowbreak{}450c\allowbreak{}4ef1}.

\FloatBarrier
\begingroup\small\raggedright

\endgroup

\end{document}